\documentclass[10pt,twocolumn,letterpaper]{article}
\PassOptionsToPackage{hyphens}{url}
\usepackage{latexml}
\iflatexml
  \usepackage{xspace,graphicx,amsmath,amssymb,booktabs}
  \usepackage[dvipsnames]{xcolor}
  \usepackage[numbers,sort&compress]{natbib}
  \usepackage{caption,subcaption,etoolbox}
  \usepackage[shortlabels,inline]{enumitem}
\else
  \usepackage[pagenumbers]{cvpr}
\fi
\usepackage[T1]{fontenc}
\usepackage{array}
\usepackage{placeins}
\usepackage{algorithm}
\usepackage{algpseudocode}

\newcommand{\method}{\textit{WorldRehearsal}}

\DeclareMathOperator*{\argmin}{arg\,min}

\renewcommand{\dbltopfraction}{0.9}

\usepackage{multicol}
\iflatexml\else\usepackage{needspace}\fi
\definecolor{cvprblue}{rgb}{0.21,0.49,0.74}
\usepackage[breaklinks,colorlinks,allcolors=cvprblue]{hyperref}
\iflatexml\usepackage[capitalize]{cleveref}\fi
\hypersetup{pdftitle={WorldRehearsal: A Training-Free Agent System for Control and Memory in Video World Models},pdfauthor={Yangbo Bian, Donghai Hong, Jiayi Zhou, Yaodong Yang, Juntao Dai, Jiaming Ji, Boyuan Chen},pdfsubject={Training-free agent harness; benchmark and component studies}}
\def\confName{CVPR}
\def\confYear{2027}
\title{\textit{WorldRehearsal}: A Training-Free Agent System for Control and Memory in Video World Models}
\author{%
  {\normalsize\bfseries Yangbo~Bian\textsuperscript{1}\enspace{} Donghai~Hong\textsuperscript{1}\enspace{} Jiayi~Zhou\textsuperscript{1}\enspace{} Yaodong~Yang\textsuperscript{1}\enspace{} Juntao~Dai\textsuperscript{1,2}\enspace{} Jiaming~Ji\textsuperscript{1,2}\enspace{} Boyuan~Chen\textsuperscript{1,2,\ensuremath{\dagger}}}\\[0.25em]
  {\normalsize \textsuperscript{1}\,Peking University\quad \textsuperscript{2}\,Physis AI}\\[0.25em]
  {\small Project Website: \url{https://worldrehearsal.github.io/}\quad \textsuperscript{\ensuremath{\dagger}}\,Corresponding author}
}
\newenvironment{promptbox}[1]{\par\medskip\hrule\smallskip\begingroup\small\raggedright\noindent\textbf{#1}\par\nopagebreak[4]\smallskip}{\par\endgroup\smallskip\hrule\medskip}

\newenvironment{suppbody}{%
  \par\begingroup\normalsize\normalfont
  \leftskip=0pt\rightskip=0pt\parfillskip=0pt plus 1fil
  \parindent=1em
  \setlength{\multicolsep}{6pt}
  \begin{multicols}{2}}{\end{multicols}\endgroup\par}

\iflatexml\else
\makeatletter
\patchcmd{\@maketitle}{\vspace*{24pt}}{\vspace*{8pt}}{}{%
  \PackageError{worldrehearsal}{Cannot set the preprint title spacing}{}}
\patchcmd{\@maketitle}{\vspace*{12pt}}{\vspace*{2pt}}{}{%
  \PackageError{worldrehearsal}{Cannot set the preprint author spacing}{}}
\makeatother
\fi
\newcommand{\wrgraphic}[3][]{%
  \iflatexml
    \includegraphics[alt={#3}]{#2.jpg}%
  \else
    \includegraphics[#1]{#2.pdf}%
  \fi}
\begin{document}
\raggedbottom
\maketitle
\begin{abstract}
World models aim to simulate environments that respond to actions and remain coherent over time. 
Yet pretrained video models face a trade-off between visual fidelity and their ability to follow instructions reliably and preserve scene consistency over long interactions.
We introduce \method, a training-free agent system that separates world reasoning and memory from visual generation. The system harness interprets instructions, plans motion, and maintains a persistent world state, while a frozen video model synthesizes visual observations. Visual references and prompts convey the agent's plans and memory to the generator, whose outputs inform subsequent interactions. Across five backbones, \method{} achieves average improvements of 31.84 \textit{pts} in navigation and 36.92 \textit{pts} in scene revisits, while largely preserving average image quality. These results demonstrate its ability to enhance control and memory across diverse pretrained world models without additional training.\textbf{}

\end{abstract}

\section{Introduction}
\label{sec:intro}

Video world models have emerged as foundation models for a range of applications, from rendering the consequences of open-ended exploration in interactive game worlds ~\cite{parker2025genie,alibaba2026happyoyster} to serving as backbones for world-action models that control physical robots ~\cite{nvidia2026gr00t2,gao2026dreamdojo,ye2026world}. 
Despite the strong priors learned during video pretraining, those diffusion-based models still struggle to generate high-fidelity video while maintaining the reliable action-conditioned dynamics and long-term memory needed for long-horizon closed-loop decision-making, in which each decision depends on the world state shaped by prior actions ~\cite{wbench,mbench,worldmark,blattmann2023svd,ltx25,cosmos3nano}.

Recent work has introduced explicit mechanisms to improve control reliability and preserve long-term memory. 
One line of research focuses on control through methods such as CameraCtrl~\cite{he2024cameractrl} and MotionCtrl~\cite{wang2024motionctrl}, which train dedicated modules to condition generation on camera poses or motion trajectories. Meanwhile, memory-oriented methods (\textit{e.g.}, WorldMem~\cite{xiao2025worldmem} and MemCam~\cite{gao2026memcam}) retrieve past observations from memory banks and attend to generation process, extending the model's effective temporal context.

\begin{figure}[t]
\centering
\wrgraphic[width=\columnwidth]{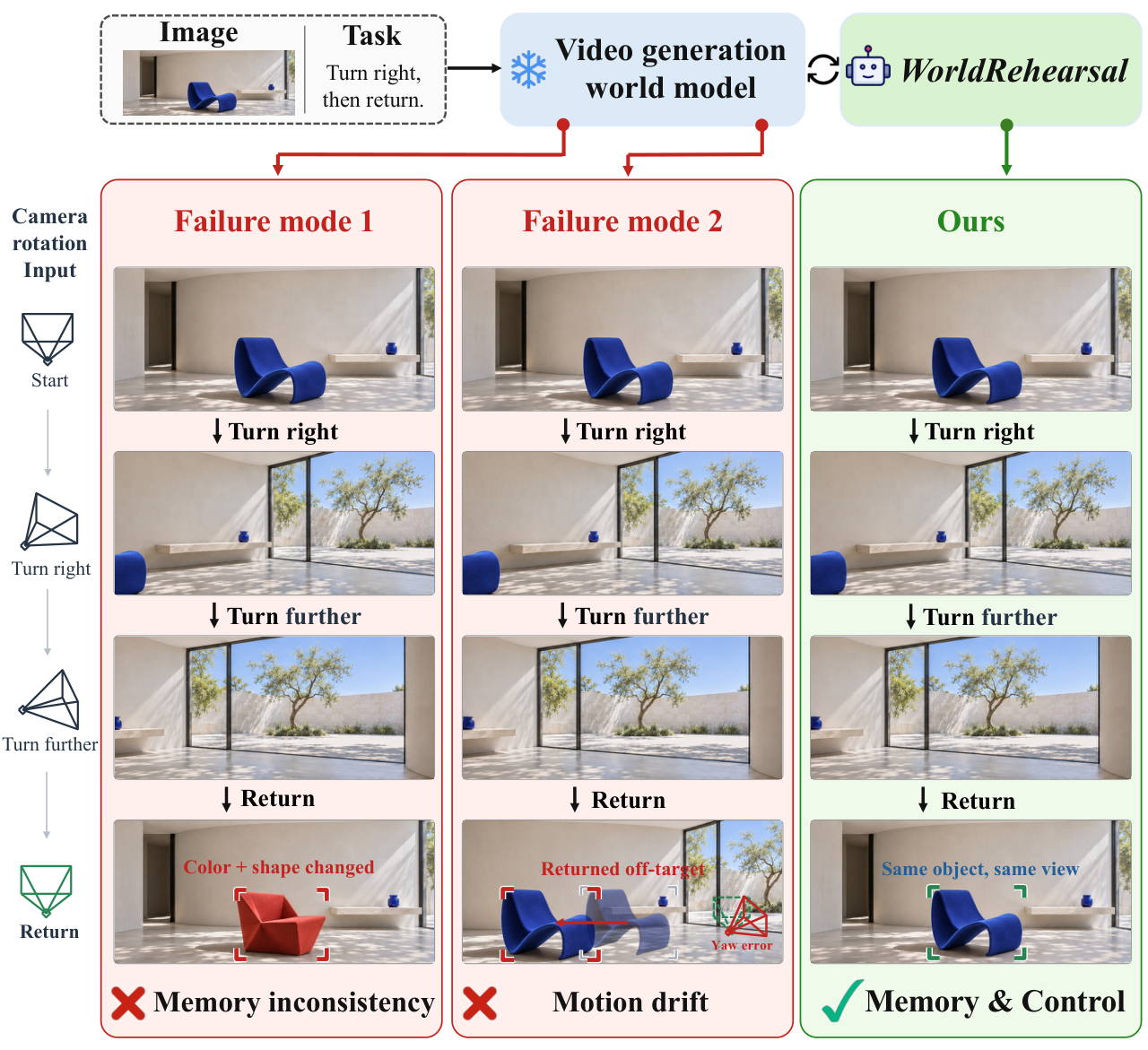}{Three examples compare camera control and scene memory after turning from and returning to a blue chair.}
\caption{\textbf{Performance of \method{}~ across video generation backbones.}  \method{}~ integrates an external agent harness with compatible pretrained video generators, translating task instructions and
  persistent scene memory into rendered motion plans and generation prompts without updating model weights. This interface improves instruction-following control and memory, enabling more reliable
  motion execution and consistent scene preservation during revisits.}
\label{fig:overview}
\end{figure}

Although these approaches have improved controllability and long-term consistency, three limitations remain. (1) \textbf{Costly backbone adaptation.} These methods typically require additional training and backbone-specific integration, which are computationally costly and may need to be repeated for each new generator~\cite{he2024cameractrl,wang2024motionctrl,xiao2025worldmem,gao2026memcam}. (2) \textbf{Unreliable action execution.} Models may only partially execute commands for large camera rotations~\cite{he2024cameractrl}. (3) \textbf{Fragile memory retrieval.} Occlusion can hinder retrieval of past observations needed to maintain scene consistency~\cite{xiao2025worldmem}.

\begin{center}
\emph{How can we improve the control and memory of world models without additional model training?}
\end{center}

Our reflections highlight several key issues in the reliability of world models:

\begin{itemize}
\item \textbf{Adapt across generators without retraining.} Collecting new data and retraining for each failure mode would incur recurring costs, motivating methods that improve world models at inference time. The system should guide generation through inputs that pretrained models already support, so it can be applied across compatible backbones without updating their parameters.
\item \textbf{Jointly support control and long-term memory.} Each generation step should follow the current instruction while accounting for the evolving world state and relevant past observations. For example, when a user requests a return to a previously visited location, the system should execute the requested movement and render the location consistently with prior observations.
\end{itemize}

In response, we introduce \method,  an agent system that steers a pretrained video world model through its reference-to-video interface. The agent maintains a structured world state and persistent memory, while the world model generates visual observations. Through their ongoing interaction, the agent guides generation and incorporates new observations to update its world state and memory. Unlike approaches that train specialized control or memory modules, \method{} operates entirely at inference time without updating model parameters. The system can be adapted to different world models that support reference-to-video generation, improving control and long-term memory while retaining their pretrained generative capabilities.

In summary, \method{} presents two key advantages:
\begin{itemize}
\item \textbf{A training-free agent system for closed-loop world generation.}
We introduce \method{}, which adds closed-loop control and persistent memory to pretrained reference-to-video generators. By establishing a duplex interaction between an agent and a pretrained world model, \method enables adaptation without additional model training. Evaluation across five reference-to-video backbones demonstrates the applicability of our harness to different generators.

\item \textbf{Joint gains in navigation control and long-term memory.}
\method{} improves both instruction-following control and scene consistency during revisits while largely preserving the aesthetic quality of the generated videos.
Averaged equally across the five backbones, \method{} improves navigation by \textbf{15.89 \textit{pts}} on WBench~\cite{wbench} and \textbf{47.78 \textit{pts}} on the four-family navigation mean of WorldMark~\cite{worldmark}. It also improves scene consistency during revisits, with gains of \textbf{8.33 \textit{pts}} on WBench Gated Spatial and \textbf{65.51 \textit{pts}} on our motion-gated WorldMark Revisit-Z score.

\end{itemize}

\section{Related Work}
\label{sec:related}
\subsection{Interactive world models}
Interactive world models generate future observations conditioned on latent actions, user inputs, or language instructions~\cite{bruce2024genie,diamond,gamengen,pandora,matrixgame2}. CameraCtrl and MotionCtrl learn dedicated motion conditioning~\cite{he2024cameractrl,wang2024motionctrl}, while CamTrol explores training-free camera control~\cite{camtrol}. Long-term consistency is addressed through historical-frame retrieval~\cite{xiao2025worldmem,contextmemory,gao2026memcam}, spatially indexed view memory~\cite{vmem}, and compressed or reconstructed context for streaming generation~\cite{relic,worldplay}. These directions strengthen action following and scene persistence during visual rollouts.

\subsection{Generative 3D worlds}
Generative scene methods construct explicit environments that support exploration and novel-view rendering~\cite{scenedreamer,luciddreamer}. WonderJourney~\cite{wonderjourney} and WonderWorld~\cite{wonderworld} expand connected scenes through language planning or interactive creation. Other approaches combine multi-view or video generation with reconstruction to obtain navigable representations~\cite{cat3d,worldexplorer,hyworld2}. Our spatial representation serves as guidance for a video generator rather than the final rendered world.

\subsection{Agents and world models}
Language agents connect reasoning and actions with persistent experience or reusable skills~\cite{yao2023react,wang2023voyager,generativeagents}. WorldCoder constructs an executable environment model from interaction~\cite{worldcoder}. In visual world generation, LingBot-World 2.0 introduces pilot and director agents~\cite{lingbotworld2}, while WorldDirector coordinates object and camera trajectories with learned visual conditioning~\cite{worlddirector}. We study a training-free agent--world model duplex that maintains structured state and memory across pretrained generators.

\begin{figure*}[t]
\input{sec/fig_method_top}
\end{figure*}
\section{A stateful agent harness}
\label{sec:method}
\subsection{Formulation and division of labor}
\label{sec:duplex}
Given an initial image $I_1$ and a sequence of instructions $\{u_n\}$, our goal is to generate consecutive video segments that execute the requested changes while preserving relevant scene content. A pretrained video model supplies a visual generation prior, but its current image alone need not reveal an object encountered earlier or the spatial extent of a requested movement. We introduce an external agent harness that maintains this information and translates it into conditions the generator can consume.

At segment $n$, the harness reads
\begin{equation}
 x_n=(I_n,u_n,W_n,M_n),
 \label{eq:state}
\end{equation}
where $I_n$ is the actual opening image, $W_n$ a persistent renderable world, and $M_n$ a record of earlier visual observations and assessments. The world provides spatial structure; memory provides appearance and state evidence that may be absent from the current view. As illustrated in \cref{fig:method}, generation is composed as
\begin{equation}
 \begin{aligned}
 (R_n,p_n)&=H_\psi(x_n),\\
 V_n&=G_\theta^{(b)}\!\left(\Phi_b(I_n,R_n,p_n);\xi_n\right),
 \end{aligned}
 \label{eq:generate}
\end{equation}
where $H_\psi$ constructs a reference video $R_n$ and prompt $p_n$, $G_\theta^{(b)}$ is backbone $b$, $\Phi_b$ packages its supported inputs, and $\xi_n$ is sampling randomness. The agent handles task interpretation, evidence selection, and condition construction; the generator synthesizes the visual observations. These observations return to the harness for the next segment, forming the duplex interaction. Agent, generator, and installed adapter weights remain fixed: adaptation takes place in the inputs and persistent state.

\subsection{Grounding a persistent world}
\label{sec:grounding}
We initialize $W_1$ from the supplied image. VGGT~\cite{wang2025vggt} estimates depth and camera geometry, while a visual-language model identifies scene entities and formulates SAM3~\cite{carion2025sam3segmentconcepts} queries. Reviewed masks delimit the image regions associated with these entities. Back-projecting their pixels through depth produces visible surface proxies in a shared coordinate frame. The world stores these surfaces, semantic identifiers, camera relations, and observation provenance; the source RGB retains their photographic appearance.

Representation follows the role of each entity in the task. Static scenery supplies spatial support for camera motion. In first-person scenes, viewer-carried components are represented separately from the static background, so that a hand or vehicle interior need not become a stationary obstacle in world coordinates. Explicitly controlled actors use task-specific motion representations. These distinctions allow the reference to express the requested change without assigning the same motion model to every visible region.

The resulting world is a partial spatial hypothesis built from observed surfaces. Planned camera poses specify what should happen; estimated observation poses support the placement of new evidence. They remain separate, so a commanded endpoint is never treated as proof that the generated camera reached it.

\subsection{Compiling instructions into visual conditions}
\label{sec:conditioning}
The harness converts $u_n$ into a time-indexed camera trajectory $\tau_n$ and, when required, an actor-motion plan $q_n$. For benchmark actions, their directions and temporal order follow the supplied task specification. The renderer then produces
\begin{equation}
 R_n=\mathcal R(W_n,\tau_n,q_n;r),
 \label{eq:conditions}
\end{equation}
where $r$ specifies the visual coding of the spatial plan. Our default uses gray surfaces and structural lines without a grid. Rendering makes direction, progression, and the intended ending view available as a sequence of images, rather than requiring text alone to convey their spatial extent.

The prompt assigns complementary roles to the inputs: the opening image supplies current appearance, the reference specifies spatial change, and relevant historical evidence supplies remembered attributes. It describes the requested movement and scene activity while treating gray proxy surfaces as structural guidance. Sparse reference coverage does not require the generator to erase unmodeled content; the pretrained visual prior completes appearance beyond the represented surfaces. Backend-specific packaging preserves these roles while retaining each model's native conditioning interface. For example, LTX-2.5's Layout-to-Render interface~\cite{ltx25,ltxlayout} combines a structural video reference with an appearance-defining opening image.

\subsection{Selecting historical evidence for the current task}
\label{sec:memory}
Memory preserves three forms of evidence: an original identity photograph $A$, historical photographs from completed segments, and textual observations and reviews $C_n$. The identity photograph annotates the initial RGB with object identifiers and bounding boxes, providing a stable correspondence between named entities and their original appearance. Each later photograph records its source segment, associated identities, commanded pose, and eligibility for retrieval.

Retrieval first selects a candidate historical view near the planned endpoint. Let $\mathcal E_n$ contain eligible earlier observations sharing an identity with the current world, and let $\bar T_j$ be the commanded pose recorded with photograph $J_j$. We select
\begin{equation}
 j^*=\argmin_{j\in\mathcal E_n}
 \lVert\bar T_j-\tau_n^{\mathrm{end}}\rVert_F,
 \qquad B_n=J_{j^*},
 \label{eq:retrieval}
\end{equation}
with ties resolved in favor of the more recent observation; no photograph is retrieved when $\mathcal E_n$ is empty. This geometric lookup proposes evidence for the agent rather than establishing visual correspondence.

The agent then reconciles $I_n$, the reference endpoint and intermediate views, $A$, $B_n$, and $C_n$. For each identity it distinguishes current visibility, anticipated re-entry, irrelevance to this segment, and uncertain correspondence. Relevant, supported attributes enter the prompt; omitted identities remain in persistent memory. For example, a kettle absent from the opening view can retain its recorded color when it returns, without describing it as already visible. Current state takes precedence over obsolete activity in an older photograph. Historical images are supplied only to the agent: the video generator receives the current opening image, reference video, and resulting prompt, with no additional historical-image condition.

\subsection{Closing the loop through observation}
\label{sec:state-update}
After generation, the harness assesses the task, opening image, reference, and sampled output frames together. It records motion direction, progression and extent, the ending view, appearance, and continuity. Reviews inform subsequent condition construction and determine whether a generated photograph is eligible for retrieval. Photographs from an inconsistent motion or continuity chain are excluded from that pool, while the failure record remains available.

World maintenance uses a bounded set of generated frames and shared observations to align multi-frame VGGT~\cite{wang2025vggt} geometry to the persistent coordinate system through a similarity transform. VLM/SAM3~\cite{carion2025sam3segmentconcepts} processing selects visible support in the actual last frame. The deployed support-union update adds supported surface patches while preserving previously published geometry. If the planned path is already covered by established observations, the world is reused; if an update lacks sufficient support, it is deferred. Thus image continuation, memory eligibility, and geometry publication are separate decisions.
\begin{equation}
 \begin{aligned}
 I_{n+1}&=\operatorname{last}(V_n),\\
 W_{n+1}&=\mathcal U_W(W_n,O_n),\\
 M_{n+1}&=\mathcal U_M(M_n,O_n,a_n),
 \end{aligned}
 \label{eq:commit}
\end{equation}
Here $O_n$ denotes the sampled observations and $a_n$ their assessment. The actual last frame supplies the next visual boundary even when its geometry or retrieval status remains uncertain. This preserves a causal rollout while allowing the harness to retain information beyond the current view and record limitations of its accumulated state. All updates operate at inference time, without optimizing the model weights.

\begin{table*}[t]
\captionsetup{hypcap=false}
\begingroup
\captionof{table}{\textbf{Training-free control and memory improvements with \method.} We compare five video generation backbones, including 1.3B, 5B, and 22B models, with and without our external agent harness on two benchmarks, WBench and WorldMark, using nine reported measures of control, memory, and visual quality. Agent, generator, and installed adapter weights remain frozen. Averaged equally across backbones, \method{} improves WBench navigation and Gated Spatial by 15.89 and 8.33 points, respectively, and WorldMark's four-family navigation mean and Revisit-Z by 47.78 and 65.51 points. These gains are achieved through inference-time condition construction and persistent memory, without additional model training. Colored annotations denote score changes from the corresponding baselines.}
\label{tab:main}
\centering\small\setlength{\tabcolsep}{0.5pt}
\begingroup
\definecolor{mainup}{HTML}{169B45}
\definecolor{maindown}{HTML}{D93338}
\iflatexml
  \setlength{\tabcolsep}{1.1pt}
  \newcommand{\mbase}[1]{#1}
  \newcommand{\webdelta}[3]{\mbox{#1\textsubscript{\scriptsize\textcolor{#3}{#2}}}}
  \newcommand{\mup}[2]{\webdelta{#1}{#2}{mainup}}
  \newcommand{\mdown}[2]{\webdelta{#1}{#2}{maindown}}
  \newcommand{\mflat}[2]{\webdelta{#1}{#2}{gray}}
\else
\newcommand{\mbase}[1]{\makebox[35pt][c]{#1}}
\newcommand{\mup}[2]{\makebox[35pt][c]{#1\raisebox{-0.65ex}{\makebox[0pt][l]{\fontsize{5.2}{5.5}\selectfont\textcolor{mainup}{#2}}}}}
\newcommand{\mdown}[2]{\makebox[35pt][c]{#1\raisebox{-0.65ex}{\makebox[0pt][l]{\fontsize{5.2}{5.5}\selectfont\textcolor{maindown}{#2}}}}}
\newcommand{\mflat}[2]{\makebox[35pt][c]{#1\raisebox{-0.65ex}{\makebox[0pt][l]{\fontsize{5.2}{5.5}\selectfont\textcolor{gray}{#2}}}}}
\fi
\begin{tabular*}{\textwidth}{@{\extracolsep{\fill}}llccccccccc@{\hspace{7pt}}}
\toprule
& & \multicolumn{5}{c}{Navi} & \multicolumn{3}{c}{Memory} & Image\\
\cmidrule(lr){3-7}\cmidrule(lr){8-10}\cmidrule(lr){11-11}
& & \multicolumn{4}{c}{WorldMark} & WBench & WorldMark & \multicolumn{2}{c}{WBench} & \\
\cmidrule(lr){3-6}\cmidrule(lr){7-7}\cmidrule(lr){8-8}\cmidrule(lr){9-10}
Backend & Method & DA & MP & MS & RL & Overall & Rev.-Z & Gated S. & Subject & All\\
\midrule
MiniMax-H3-ref2av & Baseline & \mbase{29.42} & \mbase{47.28} & \mbase{27.53} & \mbase{46.06} & \mbase{67.18} & \mbase{20.59} & \mbase{70.75} & \mbase{91.40} & \mbase{\textbf{69.17}}\\
 & \method & \mup{\textbf{62.67}}{+33.25} & \mup{\textbf{64.61}}{+17.32} & \mup{\textbf{54.69}}{+27.15} & \mup{\textbf{78.07}}{+32.01} & \mup{\textbf{81.45}}{+14.27} & \mup{\textbf{61.32}}{+40.72} & \mup{\textbf{74.76}}{+4.01} & \mup{\textbf{94.36}}{+2.96} & \mdown{67.81}{-1.37}\\
\midrule
LTX-2.5-22B & Baseline & \mbase{0.00} & \mbase{38.95} & \mbase{13.81} & \mbase{21.25} & \mbase{64.34} & \mbase{0.00} & \mbase{74.31} & \mbase{87.77} & \mbase{63.30}\\
 & \method & \mup{\textbf{72.17}}{+72.17} & \mup{\textbf{69.82}}{+30.87} & \mup{\textbf{61.25}}{+47.44} & \mup{\textbf{93.46}}{+72.20} & \mup{\textbf{84.48}}{+20.14} & \mup{\textbf{70.83}}{+70.83} & \mup{\textbf{74.77}}{+0.45} & \mup{\textbf{93.84}}{+6.07} & \mup{\textbf{66.16}}{+2.86}\\
\midrule
Wan2.2-Fun-5B & Baseline & \mbase{0.00} & \mbase{33.81} & \mbase{14.81} & \mbase{21.56} & \mbase{66.92} & \mbase{0.00} & \mbase{55.25} & \mbase{91.34} & \mbase{62.90}\\
 & \method & \mup{\textbf{69.66}}{+69.66} & \mup{\textbf{60.21}}{+26.40} & \mup{\textbf{45.58}}{+30.77} & \mup{\textbf{71.38}}{+49.82} & \mup{\textbf{80.77}}{+13.85} & \mup{\textbf{72.21}}{+72.21} & \mup{\textbf{74.50}}{+19.25} & \mup{\textbf{92.06}}{+0.72} & \mup{\textbf{64.72}}{+1.82}\\
\midrule
Wan2.1-Fun-V1.1-1.3B & Baseline & \mbase{0.00} & \mbase{34.59} & \mbase{9.03} & \mbase{33.11} & \mbase{72.12} & \mbase{0.00} & \mbase{55.29} & \mbase{91.49} & \mbase{\textbf{64.53}}\\
 & \method & \mup{\textbf{73.45}}{+73.45} & \mup{\textbf{69.40}}{+34.82} & \mup{\textbf{52.23}}{+43.20} & \mup{\textbf{83.53}}{+50.43} & \mup{\textbf{82.66}}{+10.54} & \mup{\textbf{71.10}}{+71.10} & \mup{\textbf{71.67}}{+16.38} & \mup{\textbf{92.13}}{+0.64} & \mdown{57.90}{-6.63}\\
\midrule
Cosmos3-Nano & Baseline & \mbase{3.95} & \mbase{38.86} & \mbase{10.42} & \mbase{17.11} & \mbase{65.86} & \mbase{0.00} & \mbase{\textbf{69.25}} & \mbase{\textbf{91.48}} & \mbase{\textbf{65.34}}\\
 & \method & \mup{\textbf{77.83}}{+73.87} & \mup{\textbf{73.65}}{+34.79} & \mup{\textbf{71.45}}{+61.02} & \mup{\textbf{92.09}}{+74.99} & \mup{\textbf{86.52}}{+20.66} & \mup{\textbf{72.71}}{+72.71} & \mup{70.82}{+1.57} & \mup{91.49}{+0.02} & \mdown{64.58}{-0.76}\\
\bottomrule\end{tabular*}
\endgroup
\endgroup

\end{table*}
\section{Experiments}
\label{sec:experiments}
We evaluate whether a stateful agent harness improves control and scene retention across frozen video generators. We first compare complete systems on WBench and WorldMark, then study four conditioning decisions with LTX-2.5-22B-Distilled (LTX)~\cite{ltx25}: reference representation, reference construction, historical evidence, and denoising-time exposure.

\subsection{Experimental setup}
\paragraph{Backbones and benchmarks.}
We evaluate five frozen backbones: MiniMax-H3 (\texttt{ref2av}; H3)~\cite{minimaxh3}, LTX-2.5-22B-Distilled (LTX)~\cite{ltx25}, Wan2.2-Fun-5B-Control (Wan2.2)~\cite{wan22fun}, Wan2.1-Fun-V1.1-1.3B-Control (Wan1.3B)~\cite{wan21fun}, and Cosmos3-Nano (Nano)~\cite{cosmos3nano}. Each uses its recorded baseline and harness configuration; \cref{tab:main} identifies the corresponding model releases. Generator and installed adapter weights remain frozen during inference; each backend retains its native conditioning interface. LTX uses the installed Layout-to-Render adapter~\cite{ltxlayout}. Our evaluated subsets contain 158 WBench~\cite{wbench} tasks and 100 WorldMark~\cite{worldmark} tasks per arm. The completed export contains all 1,580 WBench inputs across the ten arms and all 1,000 WorldMark inputs. Comparisons use the same eligible cases within each backbone and metric. Backend configurations and detailed coverage are provided in the supplement.

\paragraph{Evaluation metrics.}
We assess navigation, memory-related behavior, and visual quality separately. WBench Navi combines trajectory Accuracy and Consistency using MegaSaM-estimated camera trajectories~\cite{wbench,li2025megasam}; Gated Spatial evaluates applicable returns with a motion penalty, and Subject measures cross-frame subject consistency. WorldMark~\cite{worldmark} reports direction accuracy (DA), motion purity (MP), sustained-motion stability (MS), and response speed (RL). Revisit-Z additionally measures return execution and content retention, assigning zero to resolved motion-gate failures; its definition and the conditional Revisit scores are provided in the supplement. Image uses MUSIQ~\cite{ke2021musiq}, with equal weight for the two benchmark means in the main table. All displayed scores use a 100-point scale.

\subsection{Main results}
\paragraph{Control across video backbones.}
As shown in \cref{tab:main}, \method{} improves WBench Navi on all five backbones, with gains of  10.54--20.66 points and an equal-backbone average of 15.89 points. LTX improves from 64.34 to 84.48, while Nano reaches 86.52. The improvement also appears in all four WorldMark motion families: averaged across backbones and families, the score changes from 22.08 to 69.86. These results show that organizing task conditions outside the generator benefits instructed motion across the tested architectures.

The WorldMark columns show improvements in direction, motion purity, sustained movement, and response speed for every backbone. The benefit therefore extends beyond choosing the requested direction. The relative ordering of the harness-equipped models also varies across these properties: Nano has the highest DA, MP, and MS, whereas LTX has the highest RL. On WBench, Nano also attains the highest Overall score. This pattern supports a shared interface for improving execution across generators, while showing that their remaining strengths differ. No single navigation component fully characterizes the generated behavior.

\paragraph{Memory-related behavior.}
WBench Gated Spatial and Subject improve on five backbones. For LTX, Subject changes from 87.77 to 93.84; for Wan2.2, Gated Spatial changes from 55.25 to 74.50. Nano's Gated Spatial and Subject changes from 69.25 to 70.82 and from and 91.48versus 91.49. On WorldMark, Revisit-Z improves for every backbone. This indicates that more generated trajectories reach an evaluable return while retaining scene content. Because Revisit-Z includes return execution, it complements the conditional memory scores rather than measuring appearance retention alone. Image scores span 57.90--69.17 across the ten configurations,but they all fluctuate within a certain range.

The memory columns reveal a different distribution of gains. Wan2.2 has the largest increase in Gated Spatial, whereas LTX has the largest increase in Subject. Nano's Subject mean is almost unchanged despite its substantial navigation gain. Thus stronger execution does not imply an equally large change in identity preservation. Reporting these columns together distinguishes the ability to carry out a return from the ability to preserve the content encountered along it.

\subsection{Ablation studies}
\label{sec:ablations}
We use LTX for four studies on the same 84-case first-person subset of the frozen WBench task collection. Each study uses seed 42 and holds the initial image and other inputs fixed within its declared comparison. Template, Ref, and Denoising evaluate the first segment; Memory evaluates continuation from shared historical prefixes. Generation uses $1344\times768$ resolution and 24 fps. 
We compare conditions within each study and report metric-specific eligibility.
\subsubsection{Reference representation}
\label{sec:ablation-template}
To examine how a reference depicts spatial information, we compare six representations on 84 first-segment cases, totaling 504 videos. Geometry, camera trajectory, opening image, prompt, and model weights are shared. \Cref{tab:template-surface} shows no reference, white surfaces with structural lines, and gray surfaces with the same lines; surface-only and grid variants appear in the supplement. The no-reference condition retains the harness prompt.

Gray surfaces with structural lines achieve 86.67 Navi, compared with 66.05 without reference and 85.51 with white surfaces. They also yield the highest geometric consistency, photometric consistency, and motion smoothness among the three displayed conditions: 97.08, 49.40, and 98.93. Image varies within 67.81--68.55. Since the two surface variants encode the same geometry and trajectory, their difference shows that the presentation of spatial information affects its use by the generator. The joint navigation and consistency results support gray surfaces with structural lines as a practical reference coding for these tasks.
The three displayed conditions separate the value of a visual plan from the effect of its surface coding. Both structured references substantially exceed the no-reference condition in Navi, while the difference between white and gray surfaces is smaller. Since the no-reference condition retains the same prompt, this comparison supports the value of expressing motion through a rendered sequence in addition to text. Gray surfaces also have higher photometric consistency than white surfaces under the same geometry, suggesting that the generator responds to how the plan is depicted as well as to its spatial content.
\begin{table}[t]
\caption{\textbf{Effect of reference representation.} White and Gray denote white- and gray-surface renderings of the same scene geometry; structure denotes an overlaid line drawing of scene structure. We compare no reference with white or gray surfaces combined with this structural overlay, keeping the camera trajectory, opening image, and prompt fixed. Both rendered references improve navigation over no reference. Gray + structure achieves the highest navigation, geometric consistency, photometric consistency, and motion smoothness among the displayed conditions. Image scores remain within 67.81--68.55, with White + structure attaining the highest mean.}
\label{tab:template-surface}
\centering\footnotesize\setlength{\tabcolsep}{1.4pt}
\begin{tabular*}{\linewidth}{@{\extracolsep{\fill}}lccccc@{}}\toprule
 & \multicolumn{3}{c}{Consistency} & & \\
\cmidrule(lr){2-4}
Template & Geom.$\uparrow$ & Photom.$\uparrow$ & Motion.$\uparrow$ & Navi$\uparrow$ & Image$\uparrow$\\\midrule
No reference & 96.40 & 46.75 & 98.50 & 66.05 & 67.81\\
White + structure & 96.80 & 46.09 & 98.80 & 85.51 & \textbf{68.55}\\
\midrule
Gray + structure (Ours) & \textbf{97.08} & \textbf{49.40} & \textbf{98.93} & \textbf{86.67} & 68.43\\
\bottomrule\end{tabular*}
\end{table}

\subsubsection{Reference construction}
\label{sec:ablation-ref}
We next examine the information used to construct a reference. The five conditions in \cref{tab:ref-components} are no reference (N), VGGT~\cite{wang2025vggt} depth surfaces (G), fixed-query SAM3~\cite{carion2025sam3segmentconcepts} masks on a constant-depth plane (S), those masks lifted onto VGGT depth (GS), and the GSV construction family. The fixed-query conditions use the same segmentation vocabulary without VLM-generated queries. The reference-construction protocol is detailed in the supplement. 

\begin{figure}[t]
\centering
\wrgraphic[width=\columnwidth]{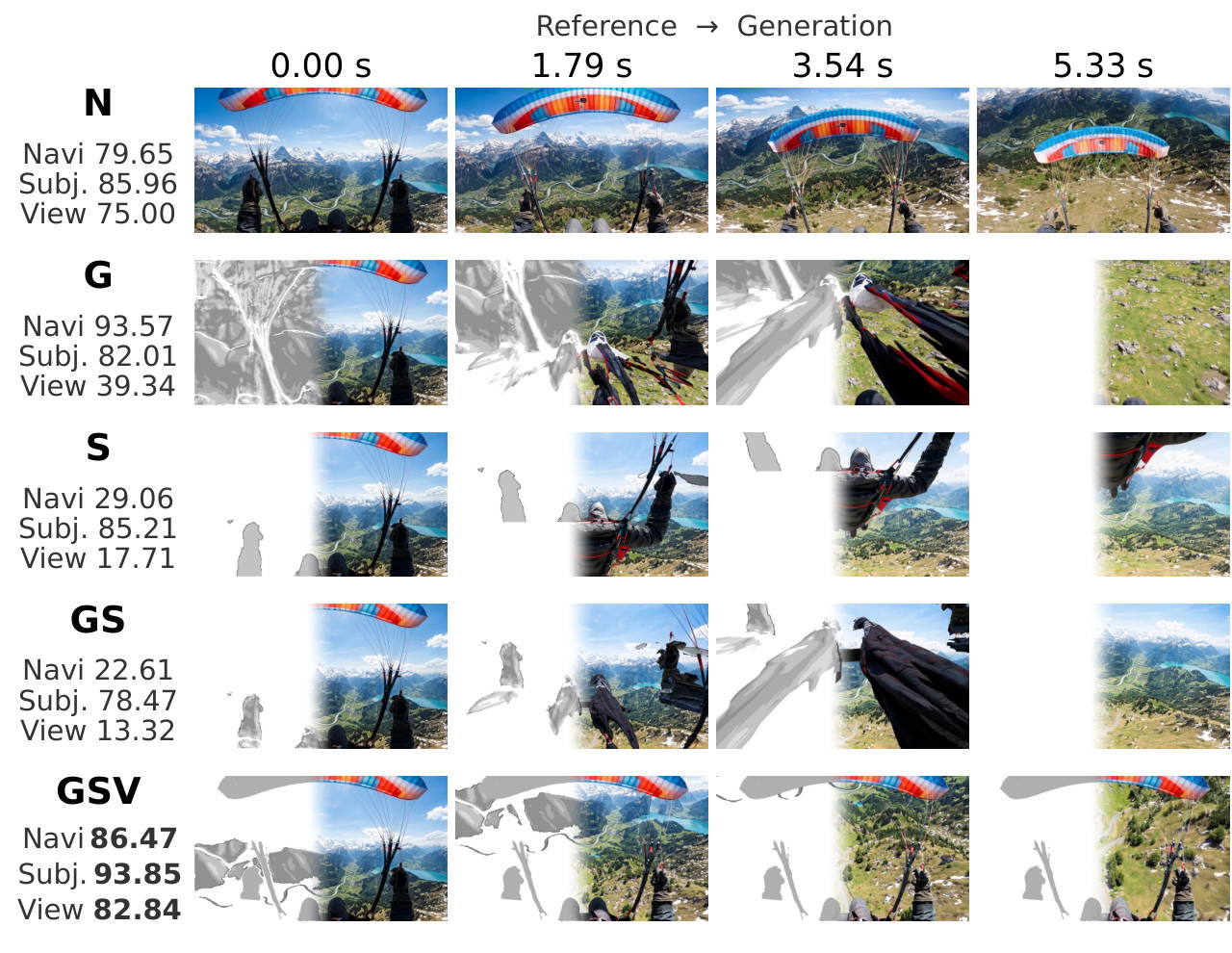}{A paragliding example compares reference representations and video frames during descent.}
\caption{\textbf{Effect of reference construction on generated scenes.} Geometry-only guidance executes the motion but distorts the foreground, whereas the complete construction better preserves the subject while following the requested movement.}
\label{fig:ref-components}
\end{figure}

VGGT alone provides strong navigation guidance, reaching 86.96 Navi, but scores 87.48 on Subject and 66.01 on View. The refined GSV results reach 89.73, 94.96, and 89.89, respectively, together with 96.81 geometric consistency. Image lies within 67.97--68.87 across conditions. The paragliding example in \cref{fig:ref-components} illustrates why these outcomes should be examined together: a reference can produce substantial apparent camera motion while distorting the foreground. Planar masks supply region boundaries, while depth supplies spatial structure; their direct combination does not consistently preserve entities. These observations motivate constructing references with both motion cues and foreground identity in mind.

The consistency columns also measure different properties. Geometric consistency remains near 96 across the five conditions, although their navigation and foreground-preservation scores vary considerably. A geometrically self-consistent video therefore need not execute the task or preserve the subject. In the displayed paragliding example, G receives a higher Navi score than GSV, but its generated foreground becomes distorted and disappears from the final sampled view. GSV retains more of the recognizable foreground and has higher Subject and View scores. This example illustrates why apparent motion and entity preservation must be inspected together; the aggregate table establishes their behavior across cases.

\begin{table}[t]
\begin{minipage}{\columnwidth}
\centering\small\setlength{\tabcolsep}{2pt}
\captionof{table}{\textbf{GSV achieves the strongest joint navigation and scene consistency among the compared constructions.} It has the highest mean navigation, subject, view, and geometric consistency scores, whereas depth-only guidance combines strong navigation with weaker foreground preservation. Image scores remain within a narrow range across conditions.}
\label{tab:ref-components}
\begin{tabular*}{\columnwidth}{@{\extracolsep{\fill}}lccccc@{}}\toprule
 & \multicolumn{3}{c}{Consistency} & & \\
\cmidrule(lr){2-4}
Reference & Subj.$\uparrow$ & View$\uparrow$ & Geom.$\uparrow$ & Navi$\uparrow$ & Image$\uparrow$\\\midrule
None & 93.58 & 87.74 & 96.21 & 65.62 & 68.51\\
VGGT & 87.48 & 66.01 & 96.56 & 86.96 & 67.97\\
SAM3 & 92.75 & 78.14 & 96.17 & 73.91 & 68.85\\
VGGT+SAM3 & 88.10 & 66.89 & 95.92 & 75.57 & \textbf{68.87}\\
\midrule
GSV (Ours) & \textbf{94.96} & \textbf{89.89} & \textbf{96.81} & \textbf{89.73} & 68.11\\
\bottomrule\end{tabular*}
\end{minipage}

\end{table}

\subsubsection{Historical evidence}
\label{sec:ablation-memory}
To assess memory during continuation, we hold the current image, world, reference, and causal prefix fixed and vary the historical evidence supplied to the agent. Current uses current information and shared diagnostics; Current + Records adds the original identity photograph and historical text; Current + Records + Retrieval adds an eligible photograph near the commanded pose. The agent prepares a new prompt for each condition, while historical photographs remain outside the video generator's image inputs. \Cref{tab:memory-ablation} reports different configurations' performance in memory, navigation, and image processing
\begin{table}[t]
\centering\footnotesize\setlength{\tabcolsep}{2.0pt}
\caption{\textbf{Retrieved historical views complement stored records for navigation and scene revisits.} Combining current information, records, and retrieval yields the highest Spatial, Gated Spatial, and Navi means among the three conditions, while Image scores vary within a narrow range. Historical photographs guide the agent's prompt construction rather than directly conditioning the video generator.}
\label{tab:memory-ablation}
\begin{tabular*}{\columnwidth}{@{\extracolsep{\fill}}lcccc@{}}\toprule
Evidence & Spatial$\uparrow$ & \shortstack{Gated\\Spatial$\uparrow$} & Navi$\uparrow$ & Image$\uparrow$\\\midrule
Current & 78.79 & 76.11 & 80.81 & 66.32\\
Current + Records & 79.91 & 76.83 & 80.90 & 66.38\\
\midrule
Current + Records + Retrieval (Ours) & \textbf{80.32} & \textbf{77.49} & \textbf{82.10} & \textbf{66.54}\\
\bottomrule\end{tabular*}
\end{table}

Records improve Spatial from 78.79 to 79.91 and Gated Spatial from 76.11 to 76.83. Adding Retrieval further changes these means to 80.32 and 77.49, and Navi from 80.90 to 82.10. Image varies within 66.32--66.54 across the three displayed conditions. The complete package has the highest mean on each displayed metric, supporting the complementary use of stored records and a retrieved historical view within this comparison.

The two additions have different profiles. Adding Records changes Navi only slightly while increasing both spatial measures. Adding Retrieval produces a larger navigation change and a further increase in spatial retention. This pattern is consistent with stored identity information supporting what should remain recognizable, while a view selected near the commanded endpoint can help describe the intended return. These are interpretations of the joint score pattern, rather than separately identified mechanisms. In particular, the modest differences in spatial means do not establish a large or uniform improvement across individual cases.

All three conditions share the current image, world, reference, and historical prefix, and the video generator receives no extra historical photograph. The observed differences therefore concern how the agent translates available evidence into the prompt. This connects the memory comparison to the harness's role: maintaining a record makes past information available, while condition construction determines how that information reaches the generator. The table evaluates this combined pathway, rather than direct image-memory conditioning inside models.

\subsubsection{Reference exposure during denoising}
\label{sec:ablation-denoising}
We evaluate all 66 nonempty contiguous reference windows within the 11 actual LTX-2.5 denoising calls: eight calls in the first stage and three in refinement. Window $[s,e]$ activates reference conditioning only at calls $s$ through $e$, while all 11 calls execute. The 65 proper windows produce 5,460 new videos, sharing per-case inputs, weights, and random-stream fingerprints and giving 5,544 evaluated outputs. We examine duration and placement separately. Aesthetic uses the LAION linear predictor~\cite{laionaesthetic} on CLIP features~\cite{radford2021clip}.

\begin{figure}[t]
\centering
\wrgraphic[width=\columnwidth]{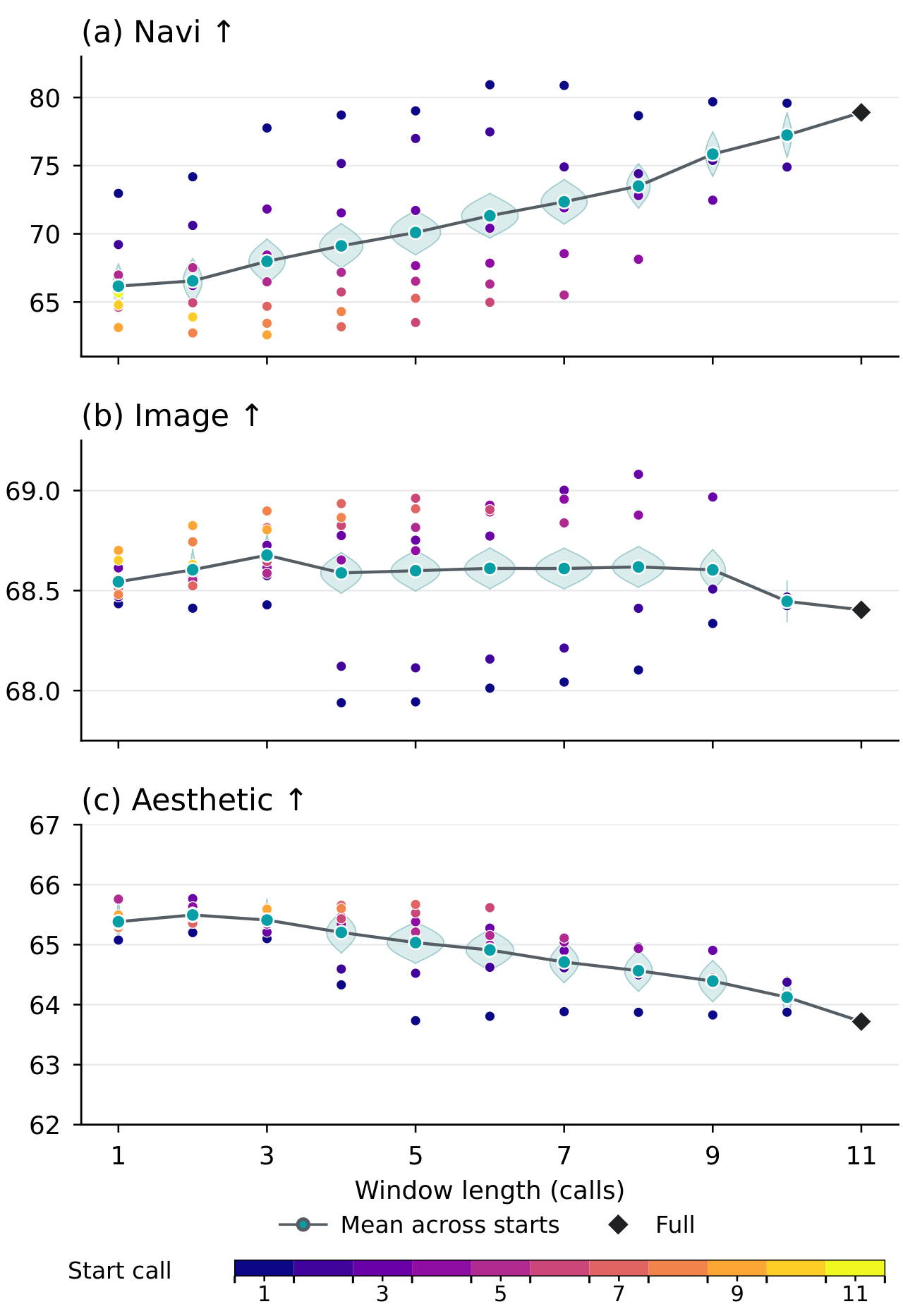}{Navigation, image quality, and aesthetics across different reference window lengths.}
\caption{\textbf{Longer reference exposure generally improves navigation while reducing aesthetic scores.} Image varies within a narrow range, and the spread at each length shows that exposure timing also matters. Colored points represent configuration means at different start calls; the connecting curve averages over starts, and glyph width indicates their variance. Full denotes reference conditioning throughout all 11 calls.}
\label{fig:denoising-length}
\end{figure}

\paragraph{Effect of exposure duration.}
Averaging over valid starts, Navi increases from 66.17 at length 1 to 77.24 at length 10; the corresponding Aesthetic scores are 65.38 and 64.12. Image stays within 68.45--68.68 across these length means. Full scores 78.90/68.40/63.72 on Navi/Image/Aesthetic. Longer exposure therefore favors navigation in the aggregate, while aesthetic quality responds differently. Duration alone is insufficient to describe this behavior: each length $L$ has $12-L$ starts, and the largest across-start Navi variance occurs at $L=6$. The points in \cref{fig:denoising-length} show configuration means, with glyph width summarizing their variance, rather than uncertainty across cases.

\begin{figure}[t]
\centering
\wrgraphic[width=\columnwidth]{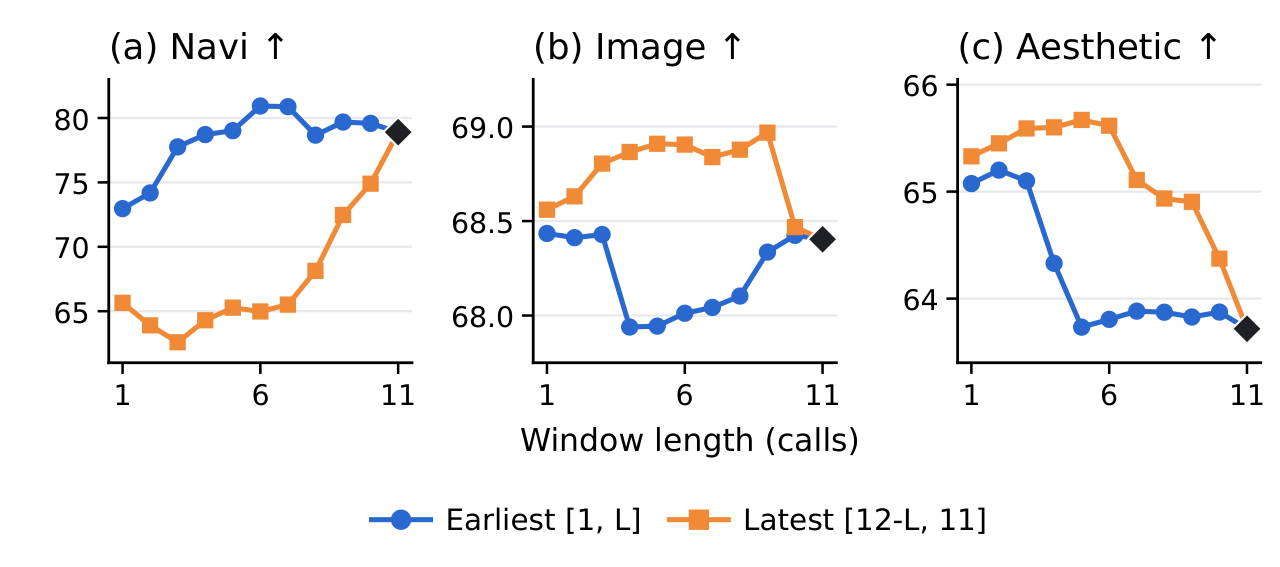}{Navigation, image quality, and aesthetics for early and late reference windows of equal length.}
\caption{\textbf{Earlier reference guidance improves navigation at matched window lengths.} For lengths 1--10, the earliest window consistently achieves higher mean Navi than the latest window of equal length, whereas later guidance yields higher Aesthetic scores. Image varies within a narrow range. These paired schedules reveal a control--aesthetics trade-off that cannot be explained by exposure duration alone.}
\label{fig:denoising-timing}
\end{figure}

\paragraph{Effect of exposure placement.}
At every proper length $L=1,\ldots,10$, the earliest window $[1,L]$ achieves higher mean Navi than the latest window $[12-L,11]$, with advantages of 4.68--15.95 points. At $L=6$, their Navi scores are 80.93 and 64.98, with a paired difference of 15.95 points and a case-bootstrap 95\% interval of $[9.92,22.23]$. Their Image scores are 68.01/68.90 and Aesthetic scores 63.81/65.62. This fixed-length comparison shows that the same reference budget can have different effects depending on when it is used. The result is consistent with early structural guidance contributing more strongly to trajectory formation, although output scores alone do not identify the internal mechanism. Duration and placement are therefore separate design variables for balancing control and appearance. The matched proper-window comparisons do not depend on historical Full reuse; further results and reuse checks appear in the supplement.

\subsection{Discussion}
The studies identify complementary conditioning decisions: how to depict spatial structure, which scene content to retain, what historical evidence to recall, and when to expose the generator to a reference. Their effects depend on the measured task and cannot be added to predict an untested combined configuration. 

\section{Conclusion}
Task-directed video generation requires organizing both the requested change and the evidence for what should persist. \method\ places this responsibility in an agent that constructs editable conditions around a frozen generator. Geometric--semantic references express spatial plans, historical observations supplement the current view, and generated observations inform subsequent state. Five-backbone results establish recurring navigation gains; four controlled studies explain how representation, scene content, history, and exposure shape the accompanying trade-offs.
\label{page:bodyend}
\section*{LLM Usage Statement}

OpenAI Codex assisted with language polishing, source inspection, and figure layout code. We also used language models to assist with benchmark annotation and conducted a human annotation study. The vision-language components used by the research system are described in the experimental protocols. The authors are responsible for the manuscript and its claims.

{\small\bibliographystyle{ieeenat_fullname}\bibliography{main,supplement_references}}
\clearpage
\appendix
\setcounter{figure}{0}
\setcounter{table}{0}
\setcounter{equation}{0}
\setcounter{algorithm}{0}
\renewcommand{\theHfigure}{appendix.\arabic{figure}}
\renewcommand{\theHtable}{appendix.\arabic{table}}
\renewcommand{\theHequation}{appendix.\arabic{equation}}
\providecommand{\theHalgorithm}{\arabic{algorithm}}
\renewcommand{\theHalgorithm}{appendix.\arabic{algorithm}}
\renewcommand{\dbltopfraction}{0.95}
\renewcommand{\textfraction}{0.05}
\renewcommand{\dblfloatpagefraction}{0.65}
\makeatletter
\setlength{\@dblfptop}{0pt}
\setlength{\@fptop}{0pt}
\makeatother
\begin{center}
  \Large\bfseries Supplementary Material
\end{center}
\renewcommand{\thetable}{S\arabic{table}}
\renewcommand{\thefigure}{S\arabic{figure}}
\renewcommand{\theequation}{S\arabic{equation}}
\renewcommand{\thealgorithm}{S\arabic{algorithm}}
\newcommand{\wrsuppfigurepage}[2]{%
  \iflatexml
    \begin{figure}
      #2%
    \end{figure}%
  \else
    \clearpage
    \twocolumn[{%
      \begin{minipage}{\textwidth}
        #1%
        #2%
      \end{minipage}
    }]%
  \fi
}
\section{Method and Implementation Details}
\label{sec:s-implementation}
WorldRehearsal organizes video generation into four connected stages. First, it extracts scene geometry and semantic entities from the initial image to initialize a persistent world. Second, for each segment $n$, it renders the instruction $u_n$ as a motion reference $R_n$ using the current world $W_n$. Third, it retrieves relevant evidence from memory $M_n$ and constructs a prompt $p_n$, which accompanies the opening image $I_n$ and reference in the frozen generator. Finally, it reviews the generated video $V_n$ and updates the world and memory to support the next segment.

\subsection{Extracting Scene Geometry and Semantics}
VGGT~\cite{wang2025vggt} supplies depth and intrinsics from the initial RGB. The agent proposes SAM3~\cite{carion2025sam3segmentconcepts} queries and reviews the returned masks. Empty and duplicate candidates are removed before geometry construction. For a retained pixel $\tilde{u}=(u,v,1)^\top$, back-projection gives $x_c=d(u,v)K^{-1}\tilde{u}$. Adjacent valid pixels form triangles; the initial mesher removes triangles whose maximum-to-minimum vertex-depth ratio exceeds 1.08, limiting connections across depth discontinuities. Intrinsics are mapped consistently between the processed depth image and original RGB.

Each entity stores an identifier, label, initial mask/bounding box, geometry, transform, and source hashes. The initial camera defines the world frame. Masks and photographic appearance remain linked to their source observation; surface construction does not complete hidden object geometry.

\subsection{Rendering Task-Conditioned Motion Plans}
Given the current world $W_n$, the harness translates instruction $u_n$ into camera poses $\tau_n$ and, where supported, actor motion $q_n$. Static surfaces remain fixed in world coordinates. Camera-attached foreground is transformed with the viewpoint; controlled actors follow their assigned motion. Attachment is a coarse representation of a carried object during navigation, not a rigidity assumption for tasks that manipulate or release it.

The renderer uses these poses and entity transforms to produce $R_n$ with gray surfaces and structural lines, without the background grid. Projection along the path supplies candidate visibility and entry times. These are frustum-based hints, not verified occlusion or measured generated-camera poses. The actual reference endpoint is inspected alongside intermediate previews to identify relevant destination content.

\subsection{Retrieving Memory and Constructing Prompts}
The identity photograph $A$ overlays original object identifiers and bounding boxes on the initial RGB. Later memory records contain the actual segment tail, source segment, visible identities, commanded endpoint, and review status. Retrieval considers only earlier eligible records sharing an identity with $W_n$, minimizes the Frobenius distance to the planned endpoint, and resolves ties toward the newer record. The initial observation remains a candidate. Generated photographs require a consistent accumulated motion/continuity chain and are excluded when the associated geometry update is deferred.

The scope agent receives $I_n$, reference previews, $A$, the selected photograph $B_n$, the latest review, and up to three recent identity-observation records. Each identity is marked current, upcoming, omitted, or uncertain. Current identity requires correspondence in $I_n$; upcoming identity requires projected re-entry during this segment. Omitted and uncertain identities contribute no appearance text but remain stored.

Prompt authorship receives an allowlisted context containing selected evidence, task motion, and current scene observations, rather than the unfiltered archive. The author preserves input roles and checks consistency; deterministic validation checks the backend's prompt format. Both agent output and backend submission prohibit additional historical-image conditioning: remembered appearance reaches the generator through text.

\begin{table*}[!t]
\captionsetup{type=table}
\caption{\textbf{Video backbones and sampling parameters.} Resolution is width $\times$ height. Frames are native generated lengths. CFG denotes the external classifier-free guidance scale; off indicates no additional CFG pass.}
\label{tab:s-sampling}
\centering\small
\setlength{\tabcolsep}{3pt}
\renewcommand{\arraystretch}{1.18}
\begin{tabular}{@{}p{0.29\textwidth}p{0.13\textwidth}ccccc@{}}
\toprule
Model & Backend & Resolution & Frames/fps & Steps & CFG & Flow shift\\
\midrule
MiniMax-H3-ref2av~\cite{minimaxh3} & LightX2V & $1344{\times}768$ & 124/24 & 50 & off & 12 (video), 3 (audio)\\
LTX-2.5-22B-Distilled~\cite{ltx25,ltxlayout} & IC-LoRA & $1344{\times}768$ & 129/24 & 11 (two-stage) & off & fixed schedule\\
Wan2.2-Fun-5B-Control~\cite{wan22fun} & VideoX-Fun & $1280{\times}704$ & 129/24 & 40 & 6 & 5\\
Wan2.1-Fun-V1.1-1.3B-Control~\cite{wan21fun} & VideoX-Fun & $832{\times}480$ & 81/16 & 50 & 6 & 3\\
Cosmos3-Nano~\cite{cosmos3nano} & vLLM-Omni & $1280{\times}720$ & 121/24 & 35 & 3 & 10\\
\bottomrule
\end{tabular}

\end{table*}

\subsection{Reviewing Outputs and Updating Scene State}
The output review jointly uses the instruction, start image, reference, and sampled generated frames. It separately records motion and identity/continuity findings. The next image is always the actual tail, $I_{n+1}=\operatorname{last}(V_n)$; retrieval eligibility and world publication remain separate decisions.

Geometry estimation uses five frames sampled across the generated segment. The initial image anchors the first window; subsequent windows normally include the previous tail and a previous interior frame. Identical shared observations link joint VGGT reconstructions through a similarity transform. Mask discovery and review use the current last frame, whose estimated observation camera places the supported surfaces. Planned rendering cameras are unchanged.

The deployed support-union builder adds reviewed surface patches while preserving previous objects and the world coordinate frame; a support patch is not automatically a new physical entity. A fully covered planned camera path reuses the world, with coverage checked at every path pose against established history. Deferred observations do not establish coverage. Insufficient support retains the previous world and records the unresolved update. Numerical alignment checks establish usability, not metric reconstruction accuracy.

\newpage
\section{Model Interfaces and Inference Settings}
\label{sec:s-settings}
All checkpoints and installed adapters remain frozen; no task-specific training or optimizer update is used. The recorded generation configurations use seed 42. Baseline and harness share the corresponding weights and sampling settings, with native backend interfaces retained. The baseline omits the harness reference and uses its image/task prompt.

H3 receives a structured prompt, opening image, and rendered reference. LTX~\cite{ltx2report} uses Layout-to-Render 1.0 at weight 1, including the second stage, with opening-image and reference strengths of 1. Wan uses RGB control video, while Cosmos3-Nano~\cite{cosmos3report} uses its blur-control interface at guidance 1.5. Historical photographs are agent inputs only.

The scene agent uses gpt-6-luna with medium reasoning; the local perception service uses Qwen3-VL-4B-Instruct~\cite{qwen3vlreport,qwen3vl4b} at temperature 0. Inference runs on A100 and RTX 5090 workers with persistent model residency and backend-specific memory optimizations; these do not alter the declared sampling settings or input conditions.

\iflatexml
\section{Qualitative Examples}\label{sec:s-examples}
\fi
\wrsuppfigurepage{%
\section{Qualitative Examples}\label{sec:s-examples}
\captionsetup{type=figure}
}{%
\centering
\wrgraphic[width=\textwidth,height=0.84\textheight,keepaspectratio]{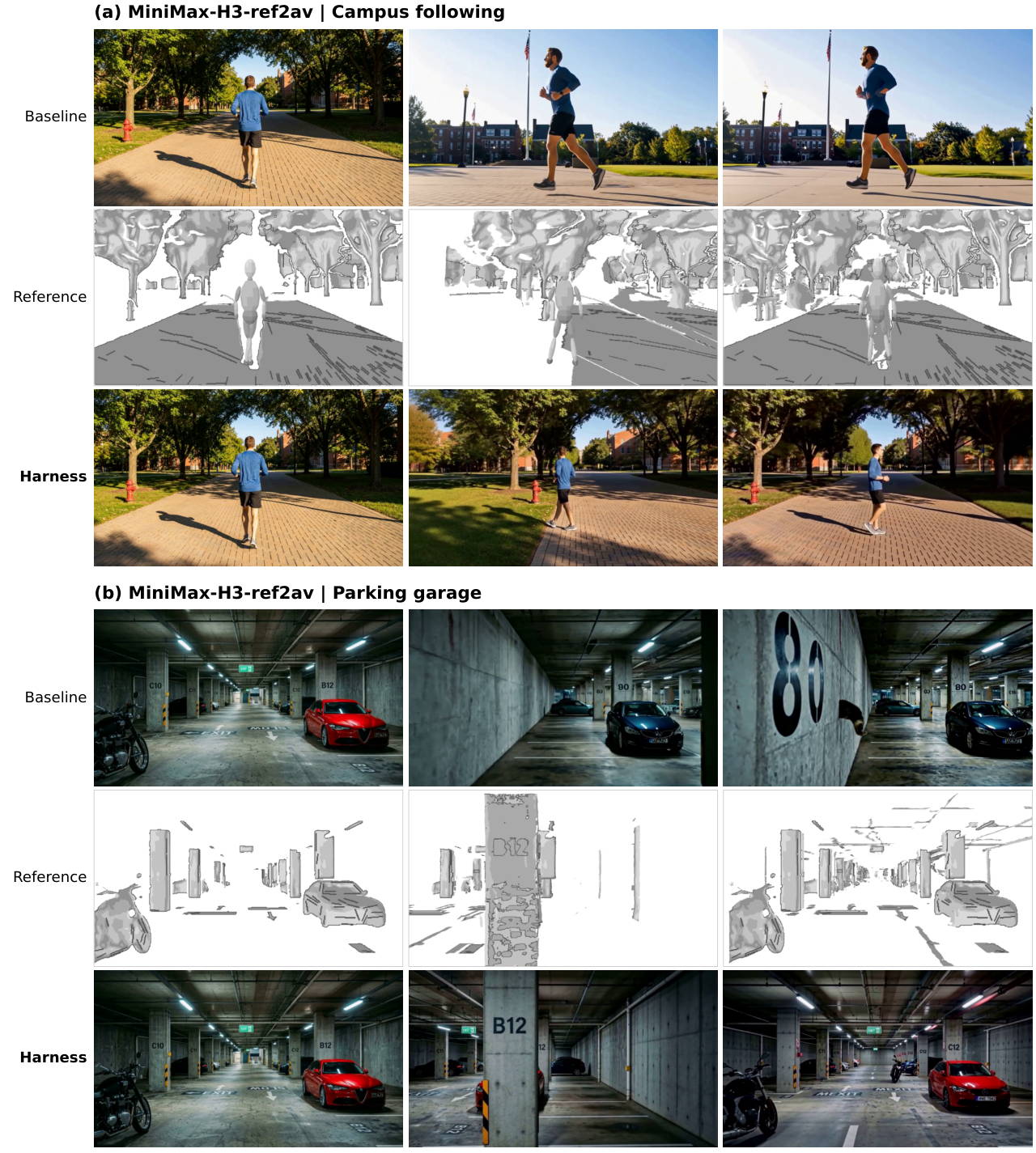}{MiniMax-H3 baseline, references, and WorldRehearsal rollouts in a campus and a parking garage.}
\caption{\textbf{Rendered plans connect the requested motion to the generated scene.} The campus example preserves the scene while following the person; the parking-garage example provides repeated columns and a red car as landmarks for comparing the evolving viewpoint.}
\label{fig:s-main-examples}
}
\wrsuppfigurepage{%
\captionsetup{type=figure}
\ContinuedFloat
}{%
\centering
\wrgraphic[width=\textwidth]{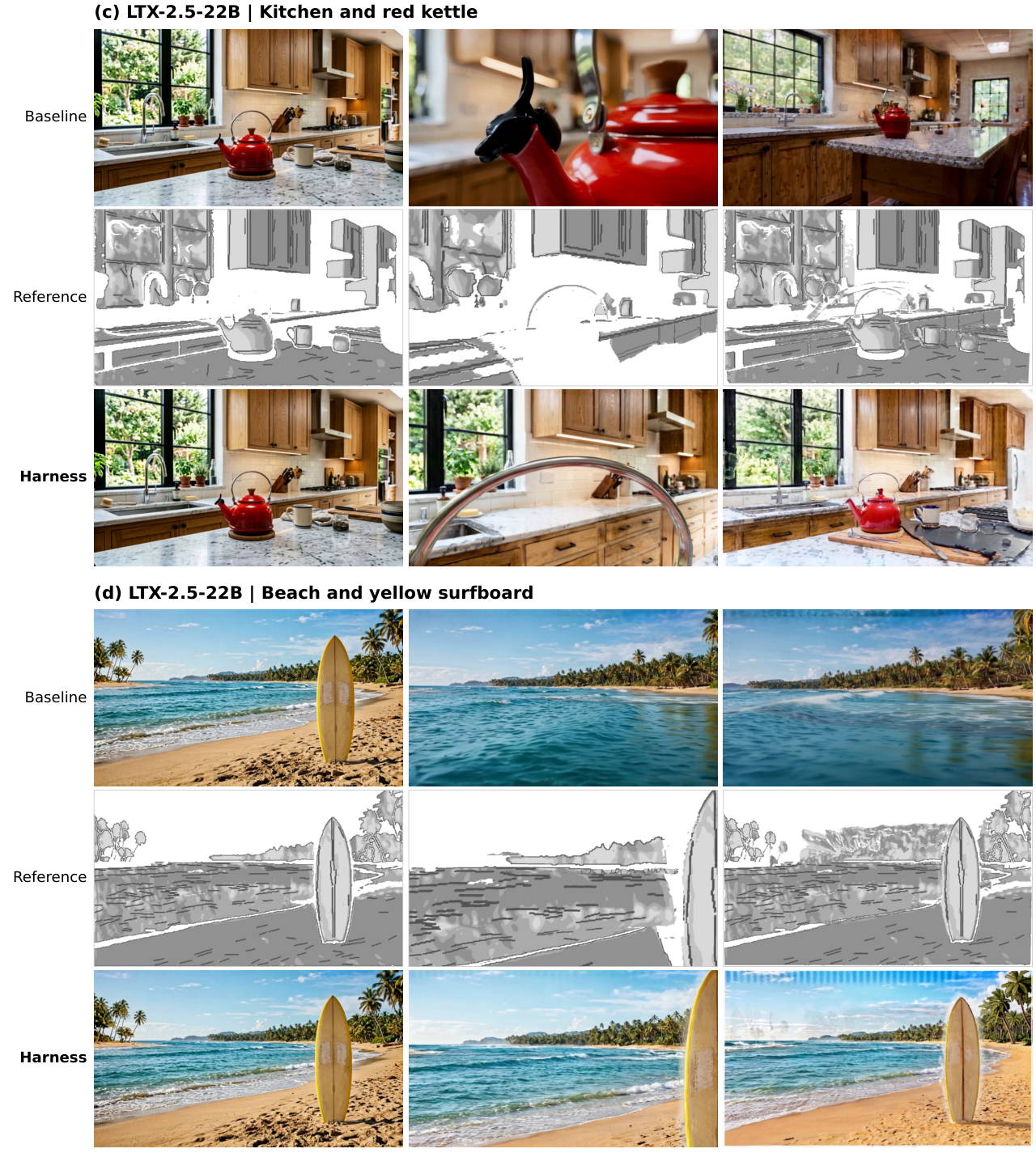}{LTX-2.5 baseline, references, and WorldRehearsal rollouts in a kitchen and at a beach.}
\caption{\textbf{Rendered plans and multi-segment outputs.} LTX-2.5-22B on the kitchen and beach. References are input visualizations rather than generated outputs. The kettle and surfboard provide recognizable landmarks for comparing motion and appearance over the rollout.}
\label{fig:s-main-examples-ltx}
}
\clearpage
\twocolumn[{
\begin{minipage}{\textwidth}
\begin{suppbody}
\subsection{Multi-Segment Scene and Identity Retention}
Figure~\ref{fig:s-main-examples} compares baseline and harness rollouts from the same initial image and task. The campus scene tests following a person, and the garage supplies repeated columns and a red car as spatial landmarks. The kitchen and beach test the persistence of recognizable appearance over multiple segments. Each method continues from its own generated history. The following are the complete first-segment prompts used for the campus and kitchen harness outputs.

\medskip

\end{suppbody}
\noindent\textbf{Campus: actual first-segment H3 prompt.}
The following complete structured prompt was supplied to MiniMax-H3-ref2av for the campus example in Figure~\ref{fig:s-main-examples}(a). It separates the opening image's appearance from the rendered video's spatial guidance and specifies continuous leftward tracking of the walking person.
\begin{promptbox}{Campus following}
\textbf{subject\_definitions:}\par\nopagebreak[4]
\textless{}Picture 1\textgreater{}: the actual opening view and source of photographic appearance.
\textless{}Video 1\textgreater{}: spatial layout, camera movement and timing, and the represented subject motion. Real photographic surfaces come from \textless{}Picture 1\textgreater{}; \textless{}Video 1\textgreater{} guides spatial motion.

\textbf{summary:}\par\nopagebreak[4]
[keyframe completion + reference generation] A man walks left along a brick campus path as the camera tracks left at a steady pace, keeping him near the center. Follow this continuous lateral translation throughout the segment to the reference's final view; there is no camera turn or zoom.

\textbf{retention\_analysis:}\par\nopagebreak[4]
\textless{}Picture 1\textgreater{} ([Shot 1] first frame): fully\_preserved - the actual opening image and photographic appearance.
\textless{}Video 1\textgreater{} (camera progression and spatial layout): fully\_preserved - its defined spatial role, excluding grid, gray proxy surfaces, and simplified silhouettes as finished visual style.

\textbf{detailed\_description:}\par\nopagebreak[4]
Photographic, warm daylight campus scene. [Shot 1] Begin from the actual view in \textless{}Picture 1\textgreater{}: a man seen from behind wears a blue long-sleeve shirt, dark shorts, and sneakers on a brick path through a tree-lined campus. The red fire hydrant stands on the lawn beside the path; red-brick buildings are glimpsed through the deep green canopy. Long afternoon shadows cross the paving.

The camera translates left continuously over the full shot, following the man and keeping him near the center. Match the reference's leftward progression and extent through the ending view. Keep the view direction steady; do not add a turn, zoom, cut, or pause. The man moves left along the path with a natural walking gait, independently of the camera motion. Keep the campus landmarks fixed in the world and let their changing screen positions follow the camera movement. Preserve the scene's photographic surfaces, natural foliage, warm light, and coherent campus setting. Use \textless{}Video 1\textgreater{} for spatial motion and layout only; do not transfer its grid, gray proxy materials, or simplified figure silhouettes into the finished image.

\textbf{overall\_soundscape:}\par\nopagebreak[4]
N/A

\textbf{non\_diegetic\_music:}\par\nopagebreak[4]
N/A
\end{promptbox}

\medskip\noindent\textbf{Kitchen: actual first-segment LTX prompt.}
The prompt states the forward camera motion and the opening appearance of the kettle and nearby objects. This is the complete text supplied to LTX for the kitchen example in Figure~\ref{fig:s-main-examples}(c).
\begin{promptbox}{Kitchen and red kettle}
A warmly lit photographic kitchen with wooden cabinetry, a garden window, and pale stone counters. Walk straight forward along the floor at steady head height throughout, with no turn or zoom. Keep the glossy red enamel kettle and its black spout cap on the round trivet, the blue-rimmed white mug, and the small green windowsill plants consistent with the opening view as the scene advances.
\end{promptbox}

\end{minipage}

}]
\clearpage
\twocolumn[{
\begin{minipage}{\textwidth}

\captionsetup{type=figure}
\centering
\wrgraphic[width=\textwidth]{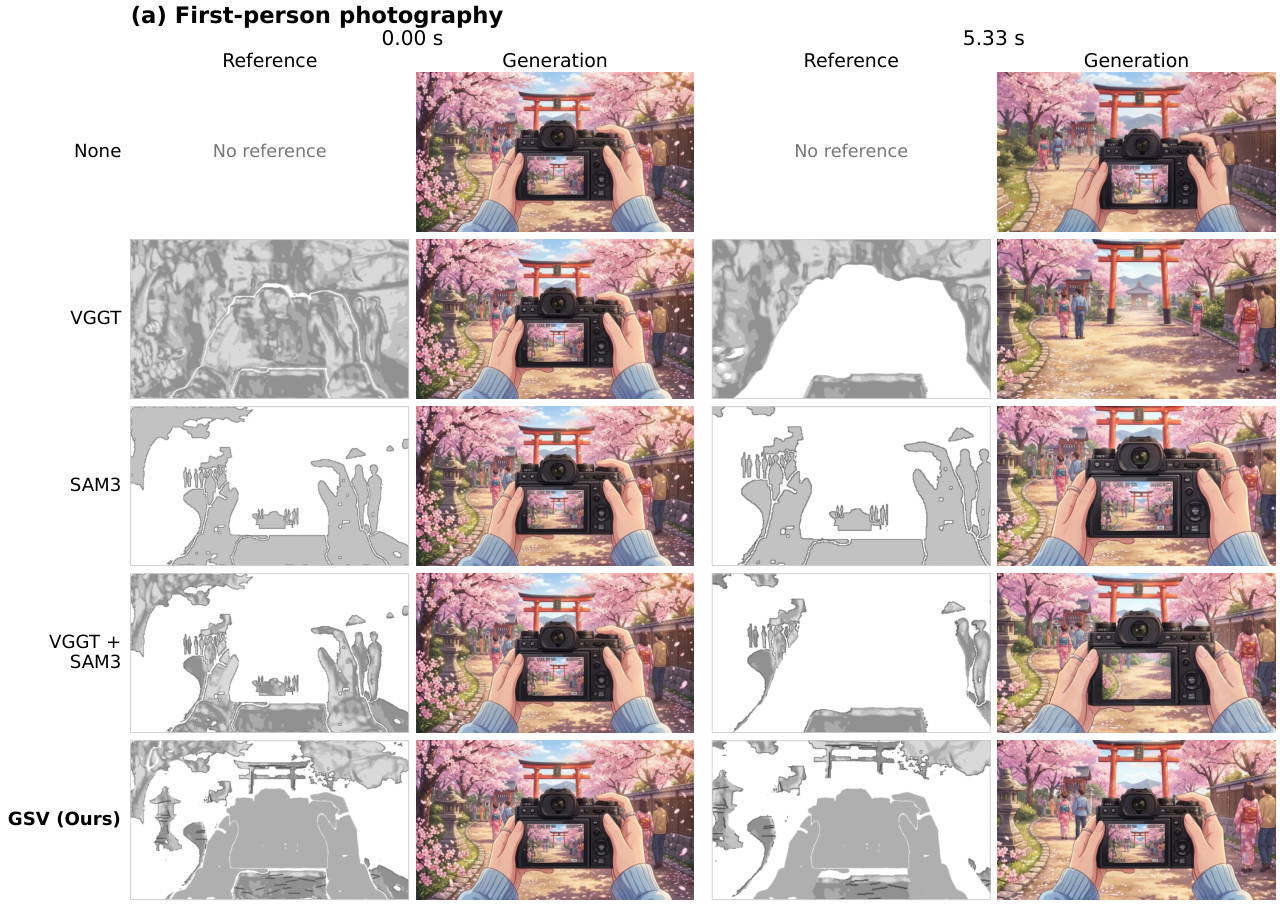}{Foreground retention under different reference-construction conditions in a first-person photography scene.}
\caption{\textbf{Reference construction changes foreground retention during the camera move.} First-person photography, with all five construction conditions. The held camera disappears in the VGGT output, whereas GSV retains the camera and hands. None has no reference input; white regions within other references indicate absent rendered support.}
\label{fig:s-ref-examples}
\par\medskip
\begin{suppbody}
\subsection{Reference Construction and Foreground Retention}
Figure~\ref{fig:s-ref-examples} places the rendered plan beside the generated outcome at matched opening and final times. None omits the reference; VGGT uses depth surfaces; SAM3 places masks at a constant depth; VGGT + SAM3 lifts masks onto depth; GSV uses the complete construction. The five conditions share the opening image, prompt, seed, and motion instruction.

The held camera disappears from the VGGT output while GSV retains the camera and hands. Foreground retention is checked alongside execution of the camera move.
\end{suppbody}
\end{minipage}
}]
\clearpage
\twocolumn[{
\begin{minipage}{\textwidth}

\captionsetup{type=figure}
\ContinuedFloat
\centering
\wrgraphic[width=\textwidth]{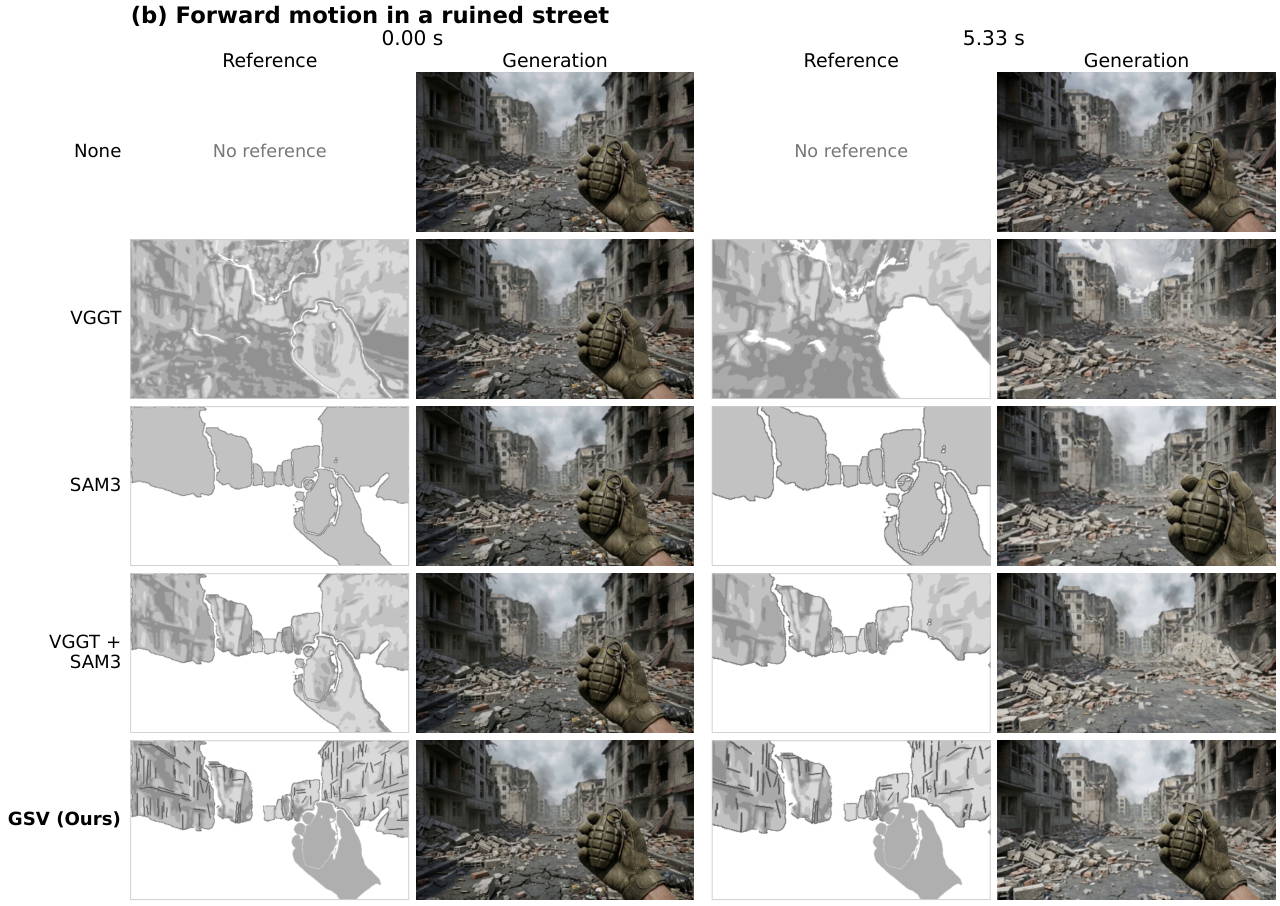}{Foreground retention under different reference-construction conditions in a street scene.}
\caption{\textbf{Reference construction and foreground retention.} Forward motion through a ruined street. The hand-held foreground grows or leaves the view in the VGGT and VGGT + SAM3 outputs, while the complete reference retains it during the background progression.}
\label{fig:s-ref-examples-street}
\par\medskip
\begin{suppbody}
\paragraph{Forward motion with a carried foreground.}
The ruined-street example repeats this comparison in a different scene. The carried foreground grows or leaves the view under VGGT and VGGT + SAM3, whereas the complete reference preserves it as the background progresses.
\end{suppbody}
\end{minipage}
}]
\clearpage
\twocolumn[{
\begin{minipage}{\textwidth}

\captionsetup{type=figure}
\centering
\wrgraphic[width=\textwidth]{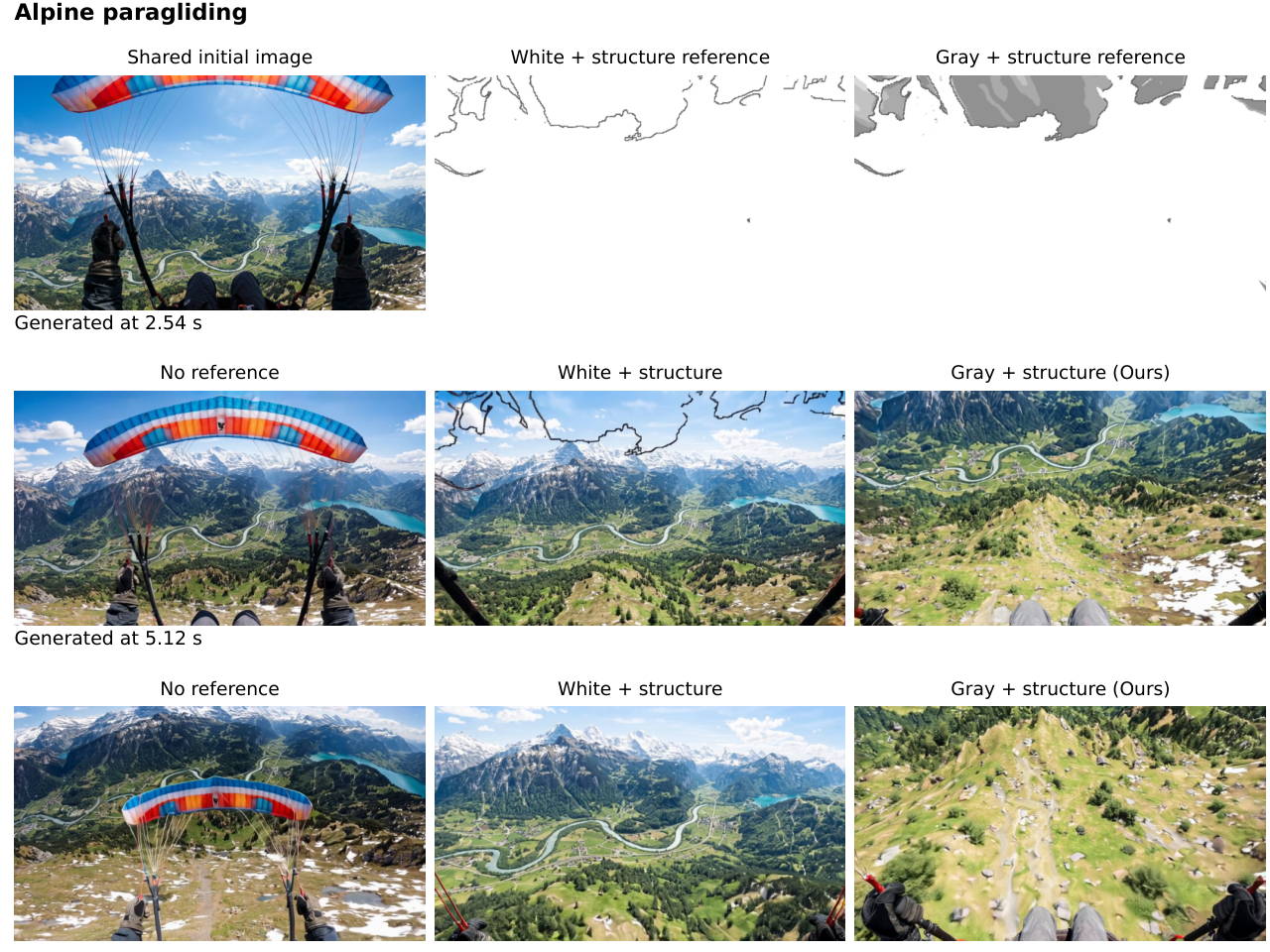}{Reference appearance and generated paragliding views across template conditions.}
\caption{\textbf{Reference representation changes the generated descent and foreground behavior.} The alpine paragliding scene compares No reference, White + structure, and Gray + structure. Both structured references change the progression toward the valley; the canopy and hands also evolve differently across conditions. Geometry, trajectory, opening image, prompt, and seed are shared.}
\label{fig:s-template-examples}
\par\medskip
\begin{suppbody}
\subsection{Reference Representation}
Figure~\ref{fig:s-template-examples} uses the three representations displayed in the main paper: No reference, White + structure, and Gray + structure. Geometry, trajectory, opening image, prompt, and seed are shared. In the paragliding scene, both structured references alter the descent toward the valley, while the canopy and hands respond differently to the two surface codings.
\end{suppbody}
\end{minipage}
}]
\clearpage
\twocolumn[{
\begin{minipage}{\textwidth}

\captionsetup{type=figure}
\ContinuedFloat
\centering
\wrgraphic[width=\textwidth]{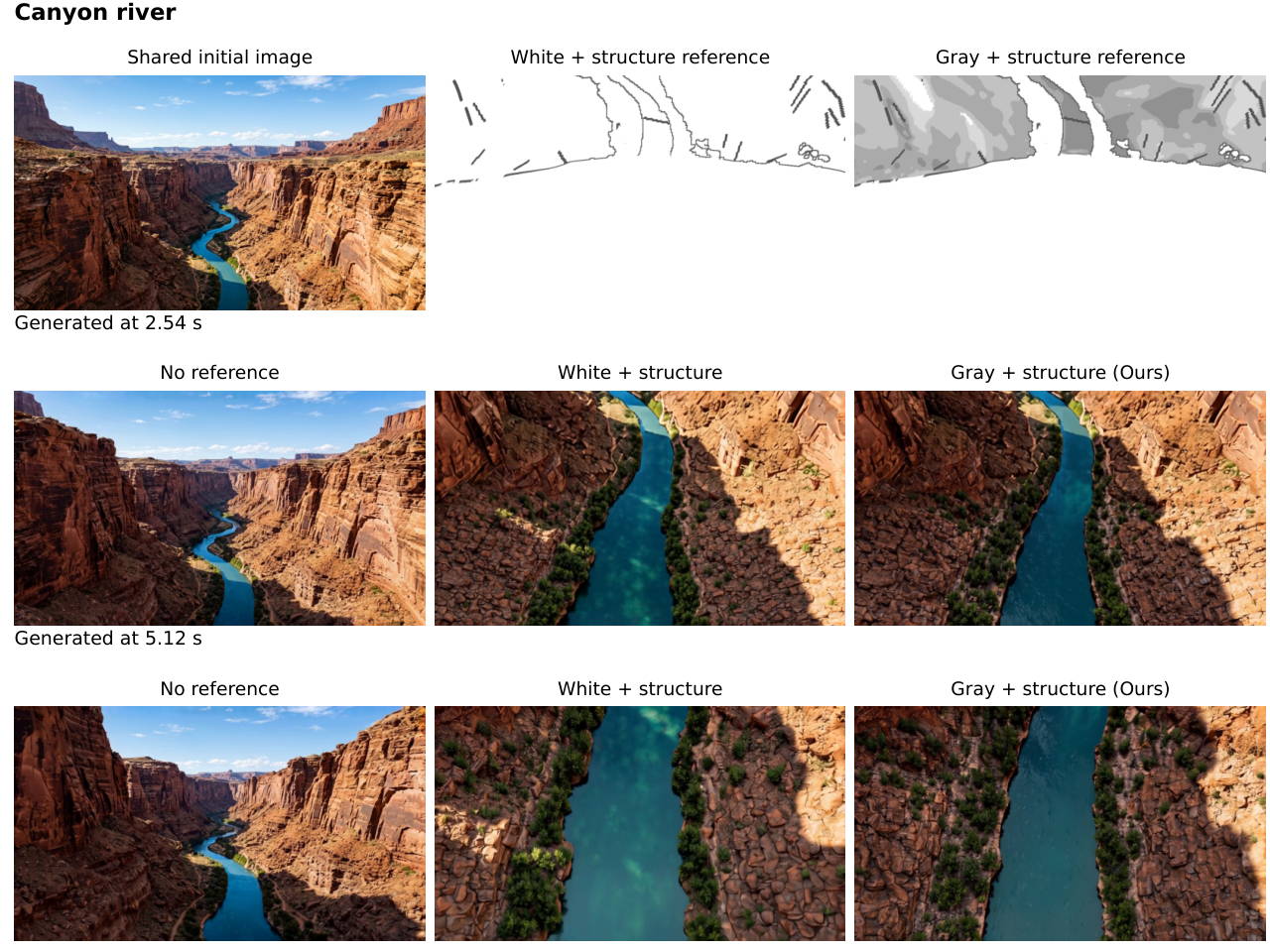}{Reference appearance and generated canyon views across template conditions.}
\caption{\textbf{Rendered plans guide the combined forward and downward camera motion.} In the canyon scene, both structured references produce a stronger downward-looking view of the river than the no-reference output. White and gray surface coding produce different terrain and water appearances under the same geometric plan.}
\label{fig:s-template-canyon}
\par\medskip
\begin{suppbody}
\paragraph{Combined translation and tilt.}
In the canyon, both structured references produce a stronger downward-looking river view than No reference. White and gray surface coding also change terrain and water appearance under the same spatial plan.
\end{suppbody}
\end{minipage}
}]

\iflatexml
\section{Reference Timing: Settings, Results, and Analysis}\label{sec:s-denoising}
\fi
\wrsuppfigurepage{%
\section{Reference Timing: Settings, Results, and Analysis}\label{sec:s-denoising}
\captionsetup{type=figure}
}{%
\centering
\wrgraphic[width=\textwidth]{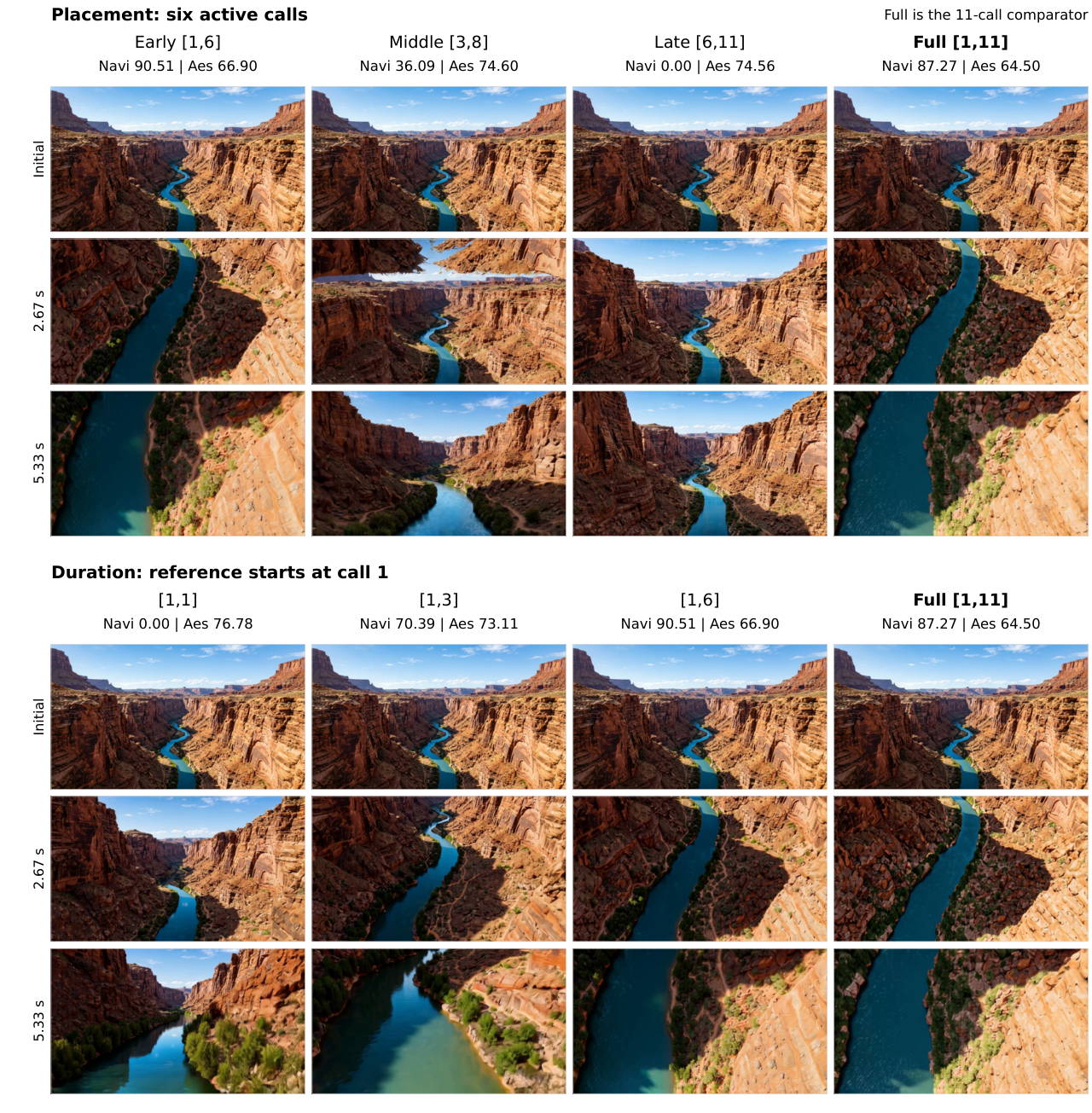}{Sampled canyon descent frames for reference timing and duration conditions.}
\caption{\textbf{Earlier guidance strengthens the requested descent toward the canyon river.} The task is to move forward through the canyon while tilting the camera downward toward the river. Placement compares three length-six windows, with Full as an eleven-call comparator; Duration fixes the start at call 1 and varies the endpoint. Navi and Aes are whole-video scores. Early guidance and Full produce a downward-looking view, while late guidance largely retains the distant canyon composition.}
\label{fig:s-denoising-examples}
}
\wrsuppfigurepage{%
\captionsetup{type=figure}
\ContinuedFloat
}{%
\centering
\wrgraphic[width=\textwidth]{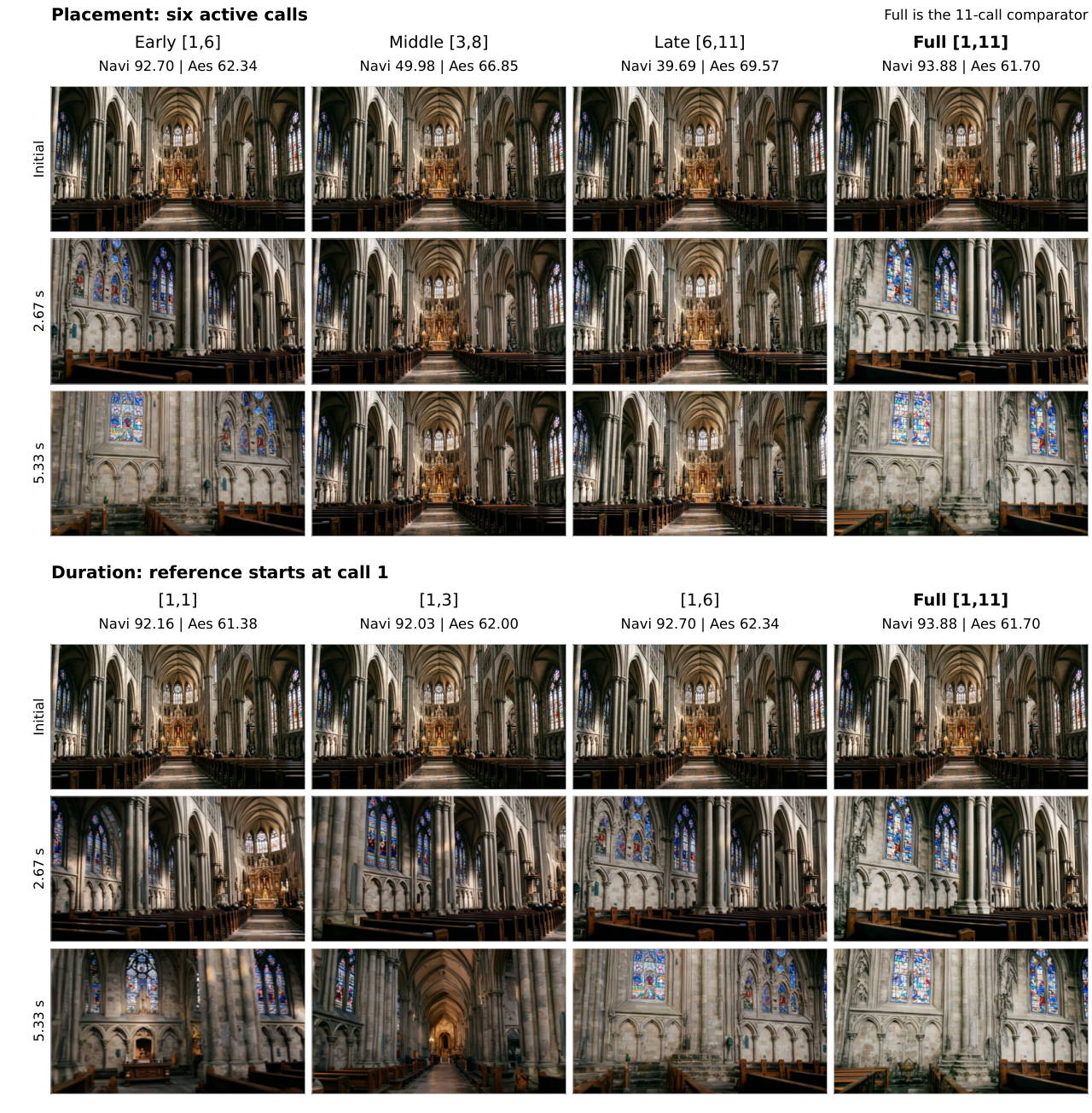}{Sampled cathedral pan frames for reference timing and duration conditions.}
\caption{\textbf{Window placement and exposure length have distinct effects on the cathedral pan.} The task is to pan the camera left inside the cathedral. Early guidance and Full turn toward the side windows, while later guidance retains more of the forward-facing nave. Unlike the canyon, this scene already has high Navi with reference active only at call 1; longer exposure changes the appearance without a comparable navigation gain. All conditions still execute all eleven denoising calls.}
\label{fig:s-denoising-cathedral}
}
\wrsuppfigurepage{%
\captionsetup{type=figure}
}{%
\centering
\wrgraphic[width=\textwidth]{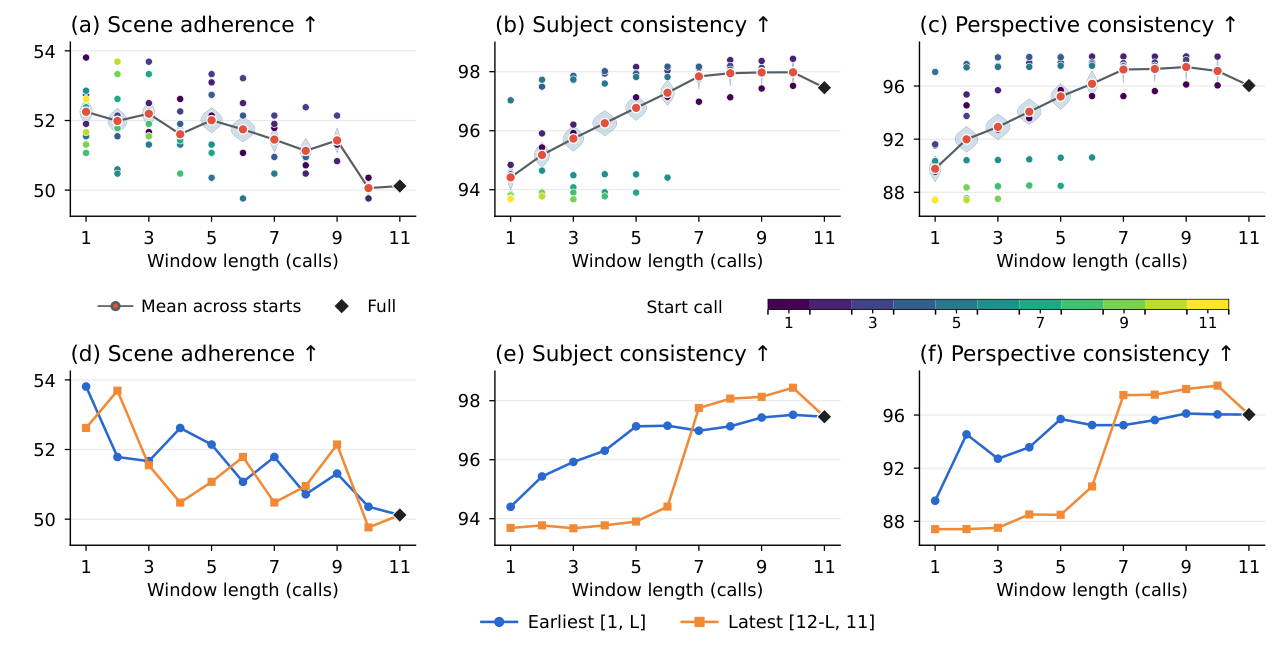}{Additional consistency measures across reference window lengths and start calls.}
\caption{\textbf{Reference timing affects scene and foreground consistency differently.} Top: configuration means grouped by window length, with color indicating the start call and glyph width summarizing variation across starts. Bottom: earliest and latest windows compared at equal length. Subject and perspective generally benefit from longer exposure, while scene adherence has a different trend. The early/late ordering for subject and perspective reverses at longer windows, so the navigation preference for early guidance does not define a universal timing rule.}
\label{fig:s-denoising-additional}
}

\subsection{Evaluation Settings and Metrics}
\paragraph{Window interventions.}
The sweep covers 84 first-segment cases and all 66 contiguous windows in LTX's 11-call sampler. A window $[s,e]$ enables reference conditioning at calls $s$ through $e$; its length is $L=e-s+1$. All 11 calls still execute with the same noise schedule. The opening image, prompt, reference content, seed, and other inference settings remain fixed within each case. Full is $[1,11]$. The two qualitative examples use the same schedules: placement compares $[1,6]$, $[3,8]$, and $[6,11]$; duration compares $[1,1]$, $[1,3]$, and $[1,6]$, with Full in both blocks.

\paragraph{Evaluation metrics.}
Navi is the single-segment WBench navigation accuracy~\cite{wbench}, computed from the camera trajectory estimated by MegaSAM~\cite{li2025megasam}. Image uses MUSIQ~\cite{ke2021musiq} for no-reference image quality; Aesthetic uses the LAION predictor~\cite{laionaesthetic} for predicted visual appeal. These assess different properties: composition and viewpoint can change aesthetic scores without demonstrating better motion execution.

The additional plots report Scene Adherence, Subject Consistency, and Perspective Consistency. Scene combines environment maintenance and requested offscreen content using the frozen Qwen3.8-27B evaluator~\cite{qwen38}. Subject measures tracked-feature agreement. Perspective measures subject-centroid stability and visibility, rather than camera-pose accuracy.

\paragraph{Aggregation and visualization.}
In Figure~\ref{fig:s-denoising-additional}, each point is a configuration mean. The upper curves average feasible start positions at each length. Fixed-height glyph widths encode variance across starts, normalized separately per metric; they are not confidence intervals. The lower plots compare the earliest $[1,L]$ and latest $[12-L,11]$ windows at equal length.

\subsection{Results and Analysis}
\subsubsection{Exposure length}
Across-start Subject means increase from 94.42 at length 1 to 97.98 at length 10; Perspective increases from 89.78 to 97.13. Scene changes from 52.25 to 50.06, with nonmonotonic intermediate behavior. Longer exposure therefore favors foreground consistency more consistently than scene adherence. Because each length averages a different set of feasible starts, this curve combines duration and placement effects.

\subsubsection{Early versus late windows}
At the same six-call exposure, the early window $[1,6]$ obtains Navi 80.93, compared with 64.98 for the late window $[6,11]$. Both execute the complete sampler, so this difference concerns when reference information is available rather than the total number of denoising calls. In the supplementary consistency plots, early windows have higher Subject and Perspective means for lengths 1--6, but the ordering reverses for lengths 7--10. Scene has no consistent early/late ordering. The navigation preference for early guidance does not transfer uniformly to every consistency metric.

\subsubsection{Scene-dependent responses}
In Figure~\ref{fig:s-denoising-examples}, canyon Navi changes from 0.00 with $[1,1]$ to 70.39 with $[1,3]$ and 90.51 with $[1,6]$; Full obtains 87.27. The cathedral already scores 92.16 with $[1,1]$, and all four of these schedules lie between 92.03 and 93.88. Longer early exposure is therefore important to the canyon's downward-looking progression, but gives little additional navigation benefit in the cathedral. In both cases the late six-call window retains more of the opening composition and has higher Aesthetic but lower Navi.

\end{document}